\documentclass[10pt,twocolumn,letterpaper]{article}

\usepackage[pagenumbers]{cvpr} %

\usepackage[T1]{fontenc} %

\usepackage{float}

\usepackage{amsthm}

\newtheoremstyle{compactstyle}%
  {6pt}                %
  {3pt}                %
  {\itshape}           %
  {}                   %
  {\bfseries}          %
  {.}                  %
  { .5em}              %
  {}                   %

\theoremstyle{compactstyle}

\newtheorem{theorem}{Theorem}

\newtheorem{proposition}{Proposition}

\newtheorem{assumption}{Assumption}

\usepackage{url}
\usepackage{footnote}
\usepackage[bottom]{footmisc}
\makeatletter
\g@addto@macro{\UrlBreaks}{\UrlOrds}
\makeatother
\usepackage{makecell}

\usepackage{epsfig}
\usepackage{graphicx}
\usepackage{amsmath}
\usepackage{amssymb}
\usepackage{bbm}
\usepackage{soul}

\usepackage{float}
\usepackage{pifont}%

\usepackage{xspace}

\newcommand{\method}{\mbox{$\delta$-APO$$}\xspace}

\usepackage{multirow}
\usepackage{color, colortbl}
\usepackage{booktabs}
\usepackage{algorithm, algpseudocode}
\usepackage{tcolorbox}
\usepackage{tabularx}
\usepackage{arydshln}
\usepackage{caption}

\usepackage{dblfloatfix}

\usepackage{tikz}
\usetikzlibrary{bayesnet}
\usetikzlibrary{arrows}
\usepackage{float}

\usepackage{wrapfig}

\definecolor{main}{HTML}{5989cf}    %
\definecolor{sub}{HTML}{cde4ff}     %
\definecolor{greyborder}{HTML}{808080}
\definecolor{lightgrey}{HTML}{D3D3D3}

\tcbset{
    sharp corners,
    colback = white,
    before skip = 0.2cm,    %
    after skip = 0.5cm      %
}                           %

\newtcolorbox{boxA}{
    fontupper = \bf,
    boxrule = 1.5pt,
    colframe = black %
}

\newtcolorbox{boxB}{
    fontupper = \bf\color{main}, %
    boxrule = 1.5pt,
    colframe = main,
    rounded corners,
    arc = 5pt   %
}

\newtcolorbox{boxC}{
    colback = sub, %
    boxrule = 0pt  %
}

\newtcolorbox{boxD}{
    colback = lightgrey, 
    colframe = greyborder, 
    boxrule = 0pt, 
    toprule = 3pt, %
    bottomrule = 3pt %
}

\newtcolorbox{boxE}{
    enhanced, %
    boxrule = 0pt, %
    borderline = {0.75pt}{0pt}{main}, %
    borderline = {0.75pt}{2pt}{sub} %
}

\newtcolorbox{boxF}{
    colback = sub,
    enhanced,
    boxrule = 1.5pt, 
    colframe = white, %
    borderline = {1.5pt}{0pt}{main, dashed} %
}

\newtcolorbox{boxG}{
    enhanced,
    boxrule = 0pt,
    colback = sub,
    borderline west = {1pt}{0pt}{main}, 
    borderline west = {0.75pt}{2pt}{main}, 
    borderline east = {1pt}{0pt}{main}, 
    borderline east = {0.75pt}{2pt}{main}
}

\newtcolorbox{boxH}{
    colback = sub, 
    colframe = main, 
    boxrule = 0pt, 
    leftrule = 6pt %
}

\newtcolorbox{boxI}{
    colback = sub, 
    colframe = main, 
    boxrule = 0pt, 
    toprule = 6pt %
}

\newtcolorbox{boxJ}{
    sharpish corners, %
    colback = sub, 
    colframe = main, 
    boxrule = 0pt, 
    toprule = 4.5pt, %
    enhanced,
    fuzzy shadow = {0pt}{-2pt}{-0.5pt}{0.5pt}{black!35} %
}

\newtcolorbox{boxK}{
    sharpish corners, %
    boxrule = 0pt,
    toprule = 4.5pt, %
    enhanced,
    fuzzy shadow = {0pt}{-2pt}{-0.5pt}{0.5pt}{black!35} %
}

\newtcolorbox{boxL}{
    fontupper = \color{main},
    rounded corners,
    arc = 6pt,
    colback = sub, 
    colframe = main!50, 
    boxrule = 0pt, 
    bottomrule = 4.5pt 
}

\newtcolorbox{boxM}{
    fontupper = \color{white},
    rounded corners,
    arc = 6pt,
    colback = main!80, 
    colframe = main, 
    boxrule = 0pt, 
    bottomrule = 4.5pt,
    enhanced,
    fuzzy shadow = {0pt}{-3pt}{-0.5pt}{0.5pt}{black!35}
}
\DeclareMathOperator{\MMD}{MMD}
\newcommand{\E}{\mathbb{E}}

\definecolor{cvprblue}{rgb}{0.21,0.49,0.74}
\usepackage[pagebackref,breaklinks,colorlinks,allcolors=cvprblue]{hyperref}

\def\confName{CVPR}
\def\confYear{2027}

\title{$\delta$-APO: Domain Adaptive Policy Optimization for \\ Large Multimodal Learning}

\author{
Thanh-Dat Truong$^{1}$, Huu-Thien Tran$^{1}$, Vinh-Tiep Nguyen$^{2}$, Ashley Dowling$^{3}$, Bhiksha Raj$^{4}$, Khoa Luu$^{1}$\\
$^{1}$CVIU Lab, University of Arkansas, USA \quad
$^{2}$University of Information Technology, VNU-HCMC \\
$^{3}$Department of Entomology and Plant Pathology, University of Arkansas, USA  \\
$^{4}$Carnegie Mellon University, USA  \\
\tt\small \{tt032, ht035, adowling, khoaluu\}@uark.edu, tiepnv@uit.edu.vn, bhiksha@cs.cmu.edu\\
\small{\url{http://uark-cviu.github.io/projects/DAPO}}
\vspace{-4mm}
}

\begin{document}
\maketitle
\begin{abstract}
Large Multimodal Models (LMMs) encounter distribution shifts when deployed in environments without target response annotations. Unsupervised domain adaptation addresses this setting, but adapting variable-length responses requires feedback that guides transfer while preserving multimodal correctness. To address this problem, we propose Domain-Adaptive Policy Optimization (\(\mathcal{D}\)-APO or \method), which derives sequence-level rewards from labeled source pairs and unlabeled target inputs without a learned reward model. Our \method approach presents two complementary signals: a domain discrepancy reward that guides target behavior toward correct source behavior, and a compatibility reward that discourages input-inconsistent alignment. Both arise as analytical witnesses of explicit Maximum Mean Discrepancy objectives over frozen reference-model representations. Group Relative Policy Optimization uses these rewards to update the LMM without human preferences or a learned value function. We establish that the dual rewards recover the adaptation policy gradient, characterize compatibility separation, and derive a target-risk bound under behavior sufficiency. Experimental results across different multimodal domain adaptation benchmarks show the State-of-the-Art (SOTA) performance of our proposed method.
\end{abstract}

\vspace{-2mm}
\section{Introduction}
\label{sec:intro}

\begin{figure}[!t]
\centering
\includegraphics[width=1.0\linewidth]{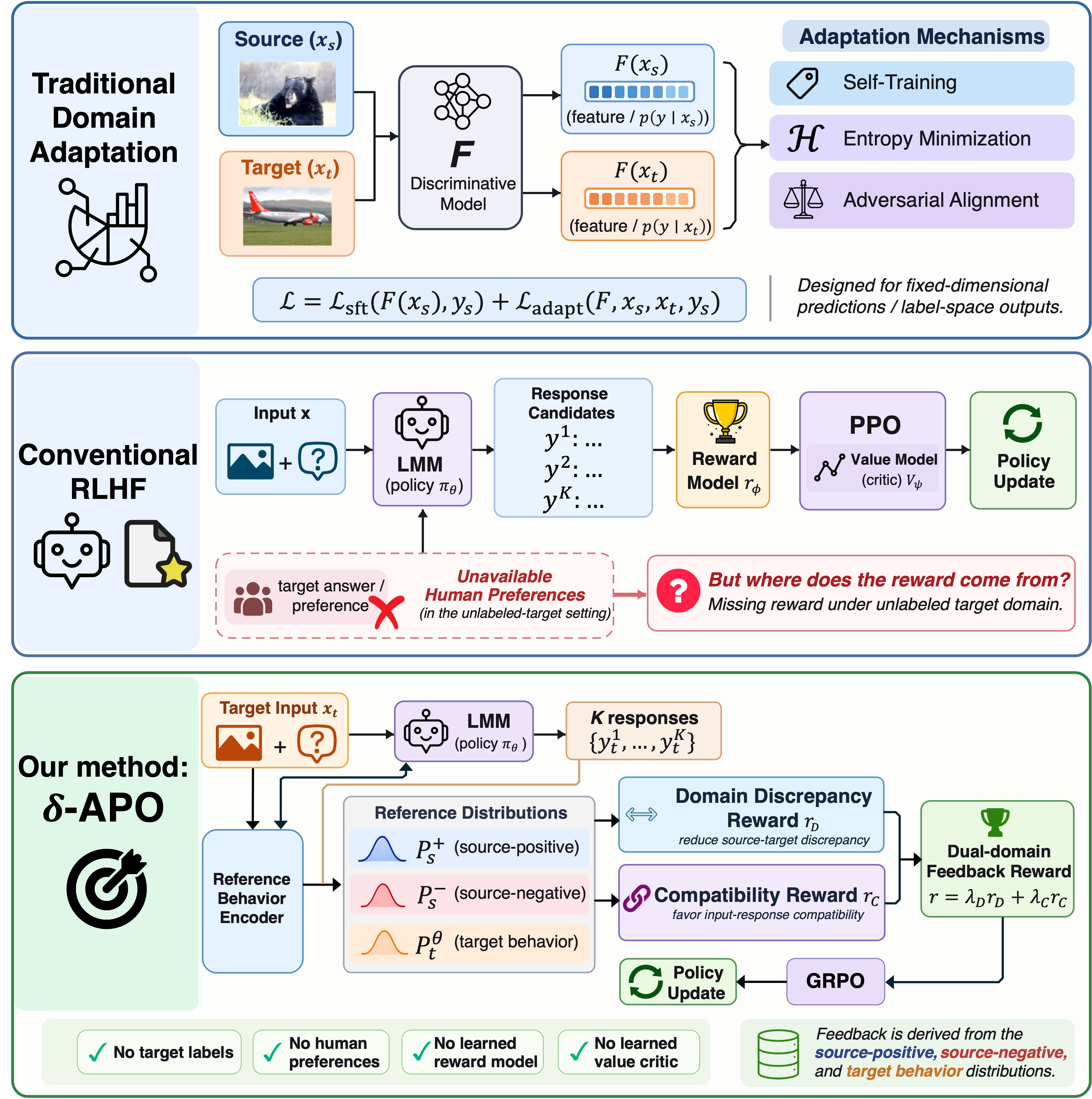}
\vspace{-5mm}
\caption{\textbf{From Discriminative Domain Adaptation to Generative Multimodal Adaptation} (Best viewed in color). 
}
\label{fig:highlight}
\vspace{-4mm}
\end{figure}

Large multimodal models (LMMs) trained on large-scale image--text datasets~\cite{truong2026phi, liu2024visual, liu2024improved, liu2024llavanext, bai2023qwen, li2022blip, li2023blip, deitke2025molmo, nguyen2024insect} have shown outstanding performance. However, deploying models in the target domain often introduces distribution shifts in visual content, questions, and expected responses.  For example, models trained on natural images may struggle with poorly framed photographs or unfamiliar document layouts. 
While target images and questions are readily available, obtaining reliable response annotations remains costly. Therefore, in this work, we consider \textbf{\textit{Unsupervised Domain Adaptation (UDA)}}, which transfers knowledge from labeled source examples to unlabeled target multimodal inputs.

Indeed, adapting LMMs without target annotations requires effective learning signals beyond conventional fine-tuning. Although parameter-efficient methods, e.g., 
LoRA~\cite{hu2022lora}, reduce training costs and continual learning supports knowledge retention~\cite{chen2024coin, truong2026phi}, neither directly addresses the lack of target supervision. Classical domain adaptation offers alternatives, including pseudo-labeling (or self-training) \cite{truong2023fredom, zhang2021prototypical, hoyer2022daformer}, entropy minimization \cite{vu2019advent, truong2021bimal}, and distribution alignment~\cite{long2015learning, tzeng2017adversarial}. However, unlike discriminative models with fixed-dimensional predictions, LMMs generate variable-length discrete responses. Pseudo-labeling can reinforce erroneous predictions, entropy minimization may increase confidence without visual grounding, and marginal distribution alignment \cite{long2015learning} can favor source-like but incorrect target responses. Although continuous feature alignment remains feasible, discrete generation complicates direct optimization of sequence-level discrepancies. These challenges raise two fundamental questions: \textit{What constitutes meaningful adaptation feedback for LMMs?} and \textit{How can it optimize a generative policy without target annotations?}

Reinforcement Learning from Human Feedback (RLHF) provides a natural connection by optimizing a generative policy through sequence-level rewards~\cite{askell2021general,yu2024rlhf}, without differentiating through sampled responses. However, conventional RLHF relies on human preferences or learned reward models that are unavailable in UDA. Moreover, Proximal Policy Optimization-based (PPO) RLHF commonly requires an additional learned value function~\cite{schulman2017proximal}. Although Group Relative Policy Optimization (GRPO)~\cite{shao2024deepseekmath} eliminates this requirement through group-relative comparisons, it still requires meaningful rewards for generated responses. Thus, \textit{how can we evaluate target responses without knowing their correct answers?}

To address these challenges, we propose \textbf{\textit{Domain-Adaptive Policy Optimization} (\(\mathcal{D}\)-APO or \method)} method, deriving sequence-level adaptation rewards from \textbf{\textit{Maximum Mean Discrepancy} (MMD)} without target annotations or learned reward models. Our key insight is to leverage analytical MMD feedback to guide generated target behaviors using labeled source knowledge. Specifically, we introduce two complementary rewards: the \textbf{\textit{Domain Discrepancy Reward}} $r_D$, encouraging target behaviors to approach the correct source-behavior distribution, and the \textbf{\textit{Compatibility Reward}} $r_C$, promoting input--response consistency by contrasting compatible and incompatible source behaviors. While $r_D$ determines \textit{where target behavior should move}, $r_C$ encourages alignment toward meaningful multimodal relationships. Together, these rewards enable GRPO-based adaptation without human preferences or learned reward/value models, with theoretical connections to distributional alignment and target-domain risk.

\noindent\textbf{Contributions.}
Our main contributions are summarized as follows. First, we \textbf{\textit{formulate UDA for LMMs as a sequence-level policy optimization problem}}, bridging conventional domain adaptation and RLHF, and leveraging GRPO to optimize unlabeled target responses without a learned value model. Second, we propose two complementary MMD-based rewards: \textbf{\textit{a domain discrepancy reward}} for aligning target behaviors with correct source behaviors and \textbf{\textit{a compatibility reward}} for preserving multimodal input--response consistency, without target annotations, human feedback, or learned reward models. Third, we \textbf{\textit{provide theoretical guarantees}} establishing the equivalence between the proposed rewards and the adaptation policy gradient, a compatibility separation margin, a conditional target-risk bound, and group-relative gradient preservation. Finally, we evaluate our approach on different LMM-native UDA benchmarks spanning general VQA, OCR, document understanding, and heterogeneous multi-source transfer. The intensive ablation study and the State-of-the-Art performance have shown the effectiveness of our approach.

\section{Related Work}
\label{sec:related}

\noindent\textbf{Unsupervised Domain Adaptation.}
Unsupervised Domain Adaptation (UDA) aims to transfer knowledge from labeled source data to unlabeled target domains, addressing distribution shifts encountered in real-world deployment.
Existing approaches have largely focused on adversarial learning~\cite{ganin2015unsupervised,tsai2018learning,tzeng2017adversarial}, self-training~\cite{zou2018unsupervised,araslanov2021dasac,zhang2021prototypical}, and distribution alignment~\cite{truong2022otadapt,truong2021bimal,truong2023fredom}.
Adversarial approaches encourage domain-invariant representations by aligning source and target features or predictions~\cite{chen2018CVPR,hong2018CVPR,tsai2018learning}, with extensions incorporating generative models~\cite{zhu2017unpaired,murez2018CVPR}, entropy minimization~\cite{vu2019advent,yan2021pixellevel}, and curriculum learning~\cite{pan2020unsupervised}.
Self-training methods have achieved promising performance through augmentation consistency~\cite{araslanov2021dasac}, prototypical pseudo-labeling~\cite{zhang2021prototypical}, and Transformer-based adaptation~\cite{hoyer2022daformer,hoyer2022hrda,hoyer2023mic}.
Prior work further explored distributional learning and fairness in domain adaptation~\cite{truong2021bimal,truong2023fredom}.
Meanwhile, continual learning has emerged as a complementary paradigm for adapting models to sequentially changing data while mitigating catastrophic forgetting~\cite{chen2024coin,zhao2025mllm, truong2026phi}.
However, these approaches primarily address discriminative predictions or sequential knowledge retention, leaving adaptation of generative LMMs under unlabeled target domains relatively unexplored.
Unlike fixed-dimensional predictions, LMMs generate variable-length responses, where pseudo-labeling may reinforce incorrect answers and marginal alignment may overlook multimodal compatibility.
Maximum Mean Discrepancy \cite{long2015learning, yan2017mind} provides an analytical measure of distribution shifts through kernel mean embeddings.
Unlike prior methods, \textit{we propose to formulate LMM domain adaptation as policy optimization}, deriving two MMD-based rewards for domain discrepancy reduction and input--response compatibility without target annotations.

\noindent\textbf{RLHF and Preference/Policy Optimization.}
RLHF uses sequence-level feedback to optimize large language model and large mulmodel models~\cite{askell2021general, yu2024rlhf,yu2024rlaif}, and 
PPO provides a conservative policy-update mechanism~\cite{schulman2017proximal}. Direct Preference Optimization (DPO) instead trains from preferred and dispreferred response pairs~\cite{rafailov2023direct}, with multimodal variants examining the role of input conditioning~\cite{wang2024mdpo}. GRPO~\cite{shao2024deepseekmath} estimates a relative baseline from groups of responses and avoids a separately learned value function. Recent work \cite{truong2026phi, truong2026mpo} further extended DPO to continual and agentic learning. 
However, these prior methods still require a human reference or label feedback.

\section{Domain Adaptive Policy Optimization}
\label{sec:method}

In UDA, we consider a labeled source dataset $\mathcal D_s=\{(x_s,y_s)\}$ and an unlabeled target dataset $\mathcal D_t=\{x_t\}$, where $x_s$ and $x_t$ are source and target inputs, and $y_s$ is an annotated source response.
Each input $x=(v,q)$ consists of visual input $v$ and a textual question or instruction $q$. 
Let $p_s(x,y)$ denote the source sampling distribution and $p_t(x)$ the target input distribution.
An LMM policy $\pi_{\theta}(y\mid x)$, parameterized by $\theta$, generates a response $y=(y_1,\ldots,y_{L_y})$ as $\pi_{\theta}(y\mid x)=\prod_{j=1}^{L_y}\pi_{\theta}(y_j\mid x,y_{<j})$,  
where $y_j$ is the token at response position $j$,
and $L_y$ is the response length.
The UDA in LMMs can be formulated as follows:
\begin{equation}
\small
\begin{split}
\mathcal L(\theta)&=\mathcal L_{\mathrm{SFT}}(\theta)+\eta\mathcal L_{\mathrm{adapt}}(\theta),\\
\end{split}
\label{eq:generic_da}
\end{equation}
where $\mathcal L_{\mathrm{SFT}}$ is the supervised fine-tuning loss on the annotated source responses, $\mathcal L_{\mathrm{adapt}}$ is the target adaptation loss, and $\eta\geq0$ balances adaptation against source supervision. 

\vspace{2mm}
\noindent\textbf{From Discriminative Predictions to Generated Responses.}
Classical UDA methods remain limited for variable-length LMM responses. Self-training \cite{hoyer2022daformer, truong2023fredom, araslanov2021dasac} can reinforce incorrect pseudo-responses, while entropy minimization \cite{vu2019advent, truong2021bimal} can increase token confidence without improving visual grounding. Marginal alignment \cite{wu2018dcan, long2015learning, Weng_2025_WACV} may suppress legitimate differences in answer distributions, and adversarial alignment \cite{tzeng2017adversarial} does not ensure that generated responses match their inputs. Moreover, sequence-level feedback cannot be directly backpropagated through discrete response sampling. These limitations motivate an adaptation signal that evaluates complete multimodal responses and explicitly connects distributional alignment to policy updates. 
We therefore derive sequence-level rewards whose policy gradient recovers the gradient of the adaptation objective.

\subsection{From Domain Adaptation to Policy Learning}
\label{sec:da_to_rl}

\begin{figure*}[!t]
\centering
\includegraphics[width=0.95\linewidth]{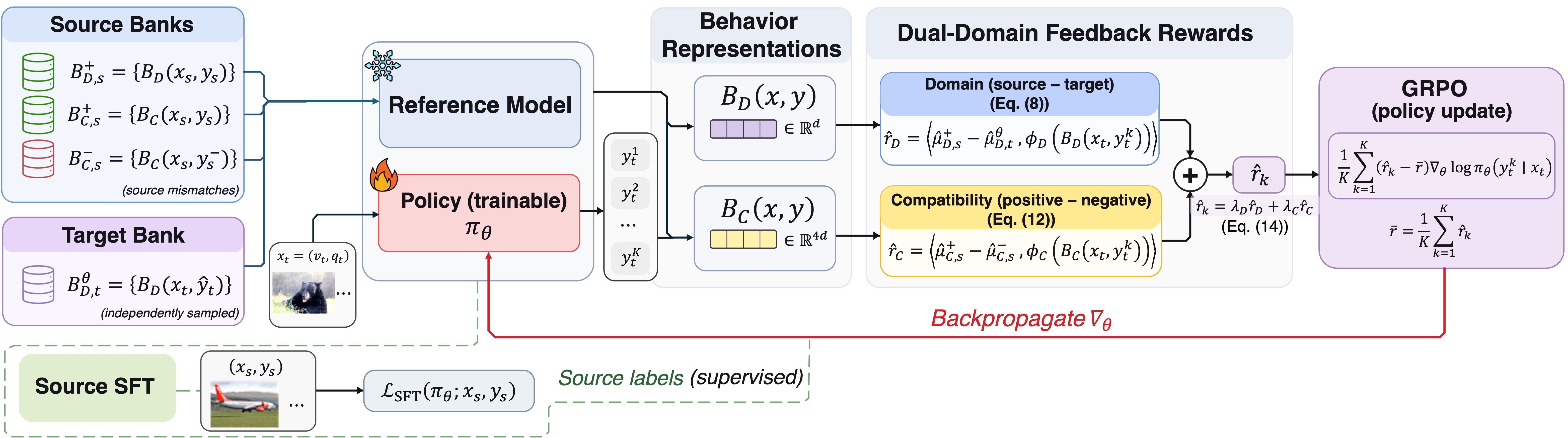}
\vspace{-2.5mm}
\caption{\textbf{Our Proposed Domain-Adaptive Policy Optimization Framework} (Best viewed in color). 
}
\label{fig:framework}
\vspace{-6mm}
\end{figure*}

Our goal is to adapt the LMM to target inputs while retaining the response supervision available in the source domain. We express this goal through policy learning as follows:
\begin{equation}
\small
\max_{\theta}\big\{-\mathcal L_{\mathrm{SFT}}(\theta)+\eta\E[r_{\theta_{\mathrm{ref}}}(x_t,y_t)]\big\}.
\label{eq:policy_adaptation_goal}
\end{equation}
The scalar $r_{\theta_{\mathrm{ref}}}(x_t,y_t)$ evaluates how a generated response supports adaptation; $\theta_{\mathrm{ref}}$ is the policy snapshot used to construct the reward.
The second term in Eqn.~\eqref{eq:policy_adaptation_goal} favors target candidates with higher adaptation rewards. 
The central challenge is to construct a sequence-level adaptation reward that encourages target responses to approach correct source behaviors while preserving multimodal compatibility. To address this challenge, we first formulate domain adaptation as policy learning, then introduce GRPO as the optimizer, and finally derive the required rewards analytically from MMD. Figure~\ref{fig:framework} illustrates the overall framework.

\vspace{1mm}
\noindent
\textbf{UDA as Policy Learning.} Inspired by RLHF \cite{schulman2017proximal}, we reformulate UDA as sequence-level policy optimization. Given a scalar reward $r(x_t,y_t)$ for a generated target response, the objective and its policy gradient are
\begin{equation}
\begin{split}
J(\theta)&=\E_{x_t\sim p_t,\,y_t\sim\pi_{\theta}(\cdot\mid x_t)}[r(x_t,y_t)],\\
\nabla_{\theta} J(\theta)&=\E[r(x_t,y_t)\nabla_{\theta}\log\pi_{\theta}(y_t\mid x_t)].
\end{split}
\label{eq:policy_gradient}
\end{equation}
This formulation optimizes discrete responses through sequence probabilities rather than differentiating through sampled tokens, with the reward held fixed during each update. However, conventional RLHF relies on human preferences or learned reward models that are unavailable for unlabeled target data. Moreover, PPO-based approaches commonly require an additional learned value function, increasing computational overhead.

\vspace{1mm}
\noindent
\textbf{Group Relative Policy Optimization.} To avoid a learned value model, we adopt GRPO~\cite{shao2024deepseekmath}. For each target input $x_t$, GRPO samples $K\geq2$ responses and estimates their relative advantages:
\begin{equation}
\footnotesize
\begin{split}
y_t^1,\ldots,y_t^K&\overset{\mathrm{i.i.d.}}{\sim}\pi_{\theta_{\mathrm{ref}}}(\cdot\mid x_t), \quad A_k=r_k-\frac{1}{K}\sum_{j=1}^{K}r_j.
\end{split}
\label{eq:center_advantage}
\end{equation}
While GRPO eliminates the need for a learned value critic, \textit{\textbf{it does not address how to obtain meaningful rewards without target annotations}}. This motivates our central insight: deriving adaptation feedback directly from distributional discrepancies. In particular, we propose two complementary MMD-induced rewards: a domain discrepancy reward $r_D$ that guides target behaviors toward correct source behaviors, and a compatibility reward $r_C$ that preserves input--response consistency.

\subsection{MMD Objectives and Dual Domain Feedback}
\label{sec:dual_reward}

\noindent\textbf{Addressing the Domain Shift.}
Correct source pairs provide a supervised reference, while generated target responses reflect the current policy under domain shift. However, measuring similarity to source behaviors alone ignores the existing target distribution. We therefore introduce the \textbf{\textit{Domain Discrepancy Reward}} $r_D$, which evaluates how each target response reduces the discrepancy between correct source and generated target behaviors, providing an explicit adaptation direction.

\vspace{1mm}
\noindent\textbf{Preserving Input--Response Compatibility.}
Distribution alignment alone may favor source-like responses that are inconsistent with target visual evidence. To address this limitation, we introduce the \textbf{\textit{Compatibility Reward}} $r_C$, which contrasts correct and incompatible source input--response pairs to encourage multimodal consistency. Our rewards are complementary: $r_D$ determines \textit{where target behavior should move}, while $r_C$ encourages \textit{which input--response relationships should be preserved} during adaptation.

In our approach, we form both rewards through \textbf{\textit{Maximum Mean Discrepancy}}, using source--target alignment and positive--negative compatibility contrasts. Their analytical witness functions provide sample-level rewards whose weighted combination recovers the adaptation policy gradient (Theorem~\ref{thm:gradient}). We first derive these rewards using two fixed behavior representations: $B_D$, which captures input-conditioned response behavior for domain alignment, and $B_C$, which encodes input--response relationships for multimodal compatibility. Both will be detailed in Sec.~\ref{sec:behavior_rep}.

\vspace{1mm}
\noindent\textbf{Correct and Incompatible Behaviors.}
For $a\in\{D,C\}$, let $P_{a,s}^+$ denote the distribution of correct source behaviors $\mathbf{z}_{a,s}^+=B_a(x_s,y_s)$, and $P_{a,t}^{\theta}$ the distribution of generated target behaviors $\mathbf{z}_{a,t}=B_a(x_t,y_t)$, where $y_t\sim\pi_{\theta}(\cdot\mid x_t)$. For compatibility, we additionally construct incompatible source behaviors:
\begin{equation}
\footnotesize
\mathbf{z}_{C,s}^-=B_C(x_s,y_s^-),\quad
y_s^-\sim\nu^-(\cdot\mid x_s,y_s),
\label{eq:negative_behavior}
\end{equation}
where $\nu^-$ samples incorrect or mismatched source responses, inducing the distribution $P_{C,s}^-$. Thus, $P_{C,s}^+$ and $P_{C,s}^-$ represent compatible and incompatible input--response relationships without requiring target annotations.

For each behavior space, we define a positive-definite kernel $k_a$ with feature map $\mathbf{\boldsymbol{\phi}}_a$ in the reproducing kernel Hilbert space $\mathcal H_a$, such that $k_a(\mathbf{u},\mathbf{z})=\langle\mathbf{\boldsymbol{\phi}}_a(\mathbf{u}),\mathbf{\boldsymbol{\phi}}_a(\mathbf{z})\rangle_{\mathcal H_a}$ and $k_a(\mathbf{z},\mathbf{z})\leq\kappa_a^2$. The corresponding kernel mean embeddings are defined as follows:
\begin{equation}
\footnotesize
\begin{split}
\mathbf{\boldsymbol{\mu}}_{a,s}^+&=\E_{P_{a,s}^+}\mathbf{\boldsymbol{\phi}}_a(\mathbf{z}),\quad
\mathbf{\boldsymbol{\mu}}_{a,t}^{\theta}=\E_{P_{a,t}^{\theta}}\mathbf{\boldsymbol{\phi}}_a(\mathbf{z}),\quad \mathbf{\boldsymbol{\mu}}_{C,s}^-=\E_{P_{C,s}^-}\mathbf{\boldsymbol{\phi}}_C(\mathbf{z}).
\end{split}
\label{eq:kernel_means}
\end{equation}
These embeddings summarize the correct source, generated target, and incompatible source behavior distributions. We denote MMD computed with $k_a$ by $\MMD_a$ and use a bounded Radial Basis Function (RBF) kernel by default.

\vspace{1mm}
\noindent
\textbf{Domain Discrepancy Reward.} Although we cannot directly identify which generated responses are incorrect without target answers, correct source pairs provide a supervised reference for the behavior we seek to transfer. Therefore, we measure the gap between this reference and the current target behavior as follows:
\begin{equation}
\footnotesize
\mathcal D_D(\theta)=\MMD_D^2(P_{D,t}^{\theta},P_{D,s}^+)
=\|\mathbf{\boldsymbol{\mu}}_{D,t}^{\theta}-\mathbf{\boldsymbol{\mu}}_{D,s}^+\|_{\mathcal H_D}^2.
\label{eq:mmd_domain}
\end{equation}
This distribution-level gap does not yet tell the policy which target candidates to reinforce. We therefore score each candidate by its agreement with the source behavior missing from the current target mean:
\begin{equation}
\footnotesize
r_D^{\theta}(\mathbf{z})=C_D^{\theta}(\mathbf{z})=\langle\mathbf{\boldsymbol{\mu}}_{D,s}^+-\mathbf{\boldsymbol{\mu}}_{D,t}^{\theta},\mathbf{\boldsymbol{\phi}}_D(\mathbf{z})\rangle_{\mathcal H_D}.
\label{eq:domain_witness}
\end{equation}
where $\mathbf{z}=B_D(x_t,y_t)$ represents the candidate and $C_D^\theta$ is the analytical witness. To see why this addresses domain shift, we rewrite the reward as two comparisons, with $\mathbf{u}$ drawn from the indicated reference distribution:
\begin{equation}
\begin{split}
r_D^{\theta}(\mathbf{z})&=\E_{\mathbf{u}\sim P_{D,s}^+}k_D(\mathbf{u},\mathbf{z})
-\E_{\mathbf{u}\sim P_{D,t}^{\theta}}k_D(\mathbf{u},\mathbf{z}).
\end{split}
\label{eq:domain_reward_kernel}
\end{equation}
The source comparison supplies evidence of successful behavior; the target comparison accounts for what the policy already produces. Among candidates with equal source similarity, one less represented in the current target distribution receives a higher reward. Adaptation can therefore favor source-supported behavior that is underrepresented on targets, rather than repeatedly reinforcing familiar outputs.

\vspace{1mm}
\noindent
\textbf{Compatibility Reward.} Closing the behavioral gap can still favor an answer that resembles source responses but contradicts its target image or question. To discourage this failure, we compare each target pair with correct and mismatched source pairs in the relational space $B_C$. The adaptation objective should favor the former relative to the latter:
\begin{equation}
\footnotesize
\mathcal D_C(\theta)=\MMD_C^2(P_{C,t}^{\theta},P_{C,s}^+)-\MMD_C^2(P_{C,t}^{\theta},P_{C,s}^-).
\label{eq:compatibility_discrepancy}
\end{equation}
Here, compatibility should depend on the input--response relationship, not on how frequently that behavior occurs on the target domain. Therefore, subtracting these two discrepancies cancels their shared target self-interaction, leaving the source compatibility contrast:
\begin{equation}
\footnotesize
\mathcal D_C(\theta)=-2\langle\mathbf{\boldsymbol{\mu}}_{C,s}^+-\mathbf{\boldsymbol{\mu}}_{C,s}^-,\mathbf{\boldsymbol{\mu}}_{C,t}^{\theta}\rangle_{\mathcal H_C}+c_C,
\label{eq:compatibility_expand}
\end{equation}
where $c_C=\|\mathbf{\boldsymbol{\mu}}_{C,s}^+\|_{\mathcal H_C}^2-\|\mathbf{\boldsymbol{\mu}}_{C,s}^-\|_{\mathcal H_C}^2$ is fixed. Thus, learning favors target relationships supported by correct source pairs over those exhibited by mismatched pairs. This gives a candidate-level reward without an annotated target answer:
\begin{equation}
\footnotesize
\begin{split}
r_C(\mathbf{z})&=C_C(\mathbf{z})=\langle\mathbf{\boldsymbol{\mu}}_{C,s}^+-\mathbf{\boldsymbol{\mu}}_{C,s}^-,\mathbf{\boldsymbol{\phi}}_C(\mathbf{z})\rangle_{\mathcal H_C},\\
r_C(\mathbf{z})&=\E_{\mathbf{u}\sim P_{C,s}^+}k_C(\mathbf{u},\mathbf{z})-\E_{\mathbf{u}\sim P_{C,s}^-}k_C(\mathbf{u},\mathbf{z}),
\end{split}
\label{eq:compatibility_witness}
\end{equation}
where $\mathbf{z}=B_C(x_t,y_t)$ encodes the candidate input--response relationship, and $C_C$ is its compatibility witness. A source-like answer is less favored when its relational features also resemble mismatched pairs. This complements $r_D$, \ie, the domain reward identifies behavior missing from the target distribution, while the compatibility reward discourages filling that gap with input-inconsistent responses. 

\noindent\textbf{Unified Adaptation Objective.}
Let $\lambda_D,\lambda_C\geq0$ weight domain discrepancy and compatibility, respectively. They control the composition of the feedback, whereas $\eta$ controls its overall contribution relative to source SFT. We define
\begin{equation}
\footnotesize
\begin{split}
\mathcal D_{\mathrm{adapt}}(\theta)&=\lambda_D\mathcal D_D(\theta)+\lambda_C\mathcal D_C(\theta), \quad \mathcal J_{\mathrm{adapt}}(\theta)=-\tfrac12\mathcal D_{\mathrm{adapt}}(\theta), 
\end{split}
\label{eq:adapt_objective}
\end{equation}
where $\mathcal D_{\mathrm{adapt}}$ is the combined discrepancy and $\mathcal J_{\mathrm{adapt}}$.
The factor $-1/2$ converts discrepancy minimization to reward maximization with the exact sample signal
\begin{equation}
\footnotesize
r_{\theta}(x_t,y_t)=\lambda_D r_D^{\theta}(\mathbf{z}_{D,t})+\lambda_C r_C(\mathbf{z}_{C,t}).
\label{eq:dual_reward}
\end{equation}
Theorem~\ref{thm:gradient} will derive Eqn.~\eqref{eq:dual_reward} from Eqn.~\eqref{eq:adapt_objective}. Substituting the reward evaluated at $\theta_{\mathrm{ref}}$ into Eqn.~\eqref{eq:policy_adaptation_goal} gives a policy objective whose gradient at $\theta=\theta_{\mathrm{ref}}$ equals that of $-\mathcal L_{\mathrm{SFT}}(\theta)+\eta\mathcal J_{\mathrm{adapt}}(\theta)$. 
This recovers the ideal discrepancy objective in Eqn.~\eqref{eq:generic_da} with 
$\mathcal L_{\mathrm{adapt}}=\mathcal D_{\mathrm{adapt}}/2$.

\vspace{1mm}
\noindent\textbf{Empirical Analytical Rewards.}
\label{sec:empirical}
In practice, we estimate Eqns.~\eqref{eq:domain_reward_kernel} and~\eqref{eq:compatibility_witness} by averaging kernel similarities over cached behavior banks. Let $\mathcal S_D^+,\mathcal S_C^+$ contain $M_+$ correct source behaviors each, and $\mathcal S_C^-$ contain $M_-$ incompatible behaviors. At each round, $\mathcal T_D$ contains $N$ behaviors generated by the base model on target inputs sampled independently of the update groups. For candidate $k$, we define $\mathbf{z}_{a,t}^k=B_a(x_t,y_t^k)$ and compute
\begin{equation}
\footnotesize
\begin{split}
\hat r_{D,k}&=\frac1{M_+}\sum_{\mathbf{u}\in\mathcal S_D^+}k_D(\mathbf{u},\mathbf{z}_{D,t}^k)
-\frac1N\sum_{\mathbf{u}\in\mathcal T_D}k_D(\mathbf{u},\mathbf{z}_{D,t}^k),\\
\hat r_{C,k}&=\frac1{M_+}\sum_{\mathbf{u}\in\mathcal S_C^+}k_C(\mathbf{u},\mathbf{z}_{C,t}^k)
-\frac1{M_-}\sum_{\mathbf{u}\in\mathcal S_C^-}k_C(\mathbf{u},\mathbf{z}_{C,t}^k).
\end{split}
\label{eq:empirical_rewards}
\end{equation}
The hats denote finite-bank estimates. The weighted sum, $\hat r_k=\lambda_D\hat r_{D,k}+\lambda_C\hat r_{C,k}$, implements Eqn.~\eqref{eq:dual_reward}. We use Gaussian RBF kernels with source-calibrated bandwidths and hold banks and rewards fixed within each update.

\subsection{Multimodal Behavior Representations}
\label{sec:behavior_rep}

To support our objectives, we define two complementary representations: $B_D$ captures input-conditioned response behavior for domain alignment, while $B_C$ captures input--response relationships for compatibility. Both are constructed using the source initial SFT reference model $\pi_{{\mathrm{sft}}}$, ensuring a consistent feature space across domains.
Given a multimodal input $x=(v,q)$ and response $y$, we extract contextualized hidden states from a fixed decoder layer.
\begin{equation}
\footnotesize
\begin{split}
H_y(x,y)&=[\mathbf{h}_j(x,y_{1:j})]_{j=1}^{L_y}\in\mathbb R^{d\times L_y},\; H_x(x)=[\mathbf{h}_i^{x}]_{i=1}^{L_x}\in\mathbb R^{d\times L_x},
\end{split}
\label{eq:hidden_states}
\end{equation}
$d$ denotes the hidden dimension and $L_x,L_y$ are the input and response lengths, and $\mathbf{h}$ is hidden features. 
THe response hidden states $H_y(x,y)$  are obtained through teacher forcing and encode each token conditioned on the multimodal input and preceding response. The input hidden states $H_x(x)$ are extracted from the causal input prefix, independently of the response. Visual tokens are projected into the decoder space.
To accommodate variable-length sequences, we compute mean-pooled representations:
\begin{equation}
\footnotesize
\bar{\mathbf{h}}_x=\frac1{L_x}\sum_{i=1}^{L_x}\mathbf{h}_i^{x},\qquad
\bar{\mathbf{h}}_y=\frac1{L_y}\sum_{j=1}^{L_y}\mathbf{h}_j(x,y_{1:j}).
\label{eq:pooling}
\end{equation}

\vspace{1mm}
\noindent\textbf{Domain Behavior Representation.}
We define $B_D$ using contextualized response states:
\begin{equation}
\footnotesize
B_D(x,y)=\operatorname{Norm}(\bar{\mathbf{h}}_y)\in\mathbb R^d.
\label{eq:domain_behavior_rep}
\end{equation}
where $\operatorname{Norm}$ is $\ell_2$-normalization.
Although only response states are pooled, they remain conditioned on the visual input and instruction, capturing generated behavior without explicitly concatenating domain-specific input features.

\vspace{1mm}
\noindent\textbf{Compatibility Behavior Representation.}
To capture multimodal input--response consistency, we combine pooled states with their feature-wise interactions:
\begin{equation}
\footnotesize
B_C(x,y)=\operatorname{Norm}\big([\bar{\mathbf{h}}_x;\bar{\mathbf{h}}_y;\bar{\mathbf{h}}_x\odot\bar{\mathbf{h}}_y;|\bar{\mathbf{h}}_x-\bar{\mathbf{h}}_y|]\big)\in\mathbb R^{4d},
\label{eq:compatibility_behavior_rep}
\end{equation}
where $[\cdot;\cdot]$ and $\odot$ denotes concatenation and element-wise multiplication. The four components represent input semantics, contextualized response semantics, feature-wise agreement, and mismatch. Unlike $B_D$, $B_C$ explicitly models their relationships to support the compatibility reward. 

\vspace{1mm}
\noindent\textbf{Constructing Incompatible Source Behaviors.}
We construct $P_{C,s}^-$ by pairing source inputs $x_s$ with mismatched responses $y_s^-$ and re-encoding $B_C(x_s,y_s^-)$. Negatives are obtained through in-batch mismatching or retrieval of similar questions with different answers. We exclude responses equivalent to accepted source answers and favor comparable answer types and lengths to avoid superficial shortcuts.

\subsection{Overall Training Objective}
\label{sec:training}

Following GRPO~\cite{shao2024deepseekmath}, we combine the empirical rewards before group standardization. For $\hat r_k=\lambda_D\hat r_{D,k}+\lambda_C\hat r_{C,k}$, the advantage is $\hat A_k=\frac{\hat r_k-\bar{\hat r}}{s_{\hat r}+\epsilon_A}$, 
where $\bar{\hat r}$ and $s_{\hat r}$ are the group mean and standard deviation, and $\epsilon_A>0$ prevents division by zero. For token $j$ of candidate $k$, the importance ratio is
\begin{equation}
\footnotesize
\rho_{k,j}(\theta)=\frac{\pi_{\theta}(y_{t,j}^k\mid x_t,y_{t,<j}^k)}{\pi_{\theta_{\mathrm{ref}}}(y_{t,j}^k\mid x_t,y_{t,<j}^k)},
\label{eq:token_ratio}
\end{equation}
where $y_{t,j}^k$ and $y_{t,<j}^k$ denote the token and its preceding prefix. With clipping threshold $\varepsilon>0$, its contribution is
\begin{equation}
\footnotesize
u_{k,j}(\theta)=\min\{\rho_{k,j}(\theta)\hat A_k,\operatorname{clip}(\rho_{k,j}(\theta),1-\varepsilon,1+\varepsilon)\hat A_k\}.
\label{eq:clipped_term}
\end{equation}
The regularized GRPO surrogate is defined as:
\begin{equation}
\footnotesize
\mathcal G(\theta)=\E_{\mathrm{ref}}\left[\frac1K\sum_{k=1}^K\frac1{L_k}\sum_{j=1}^{L_k}\big(u_{k,j}(\theta)-\beta d_{k,j}(\theta)\big)\right],
\label{eq:grpo_objective}
\end{equation}
where $\E_{\mathrm{ref}}$ averages over target inputs and rollout groups, $L_k$ is the response length, and $d_{k,j}$ is the Kullback-Leibler (KL) divergence from $\pi_\theta$ to $\pi_{\mathrm{ref}}$ at the sampled prefix, weighted by $\beta\geq0$. Replacing the expected reward in Eqn.~\eqref{eq:policy_adaptation_goal} with this surrogate gives $\min_{\theta}\{\mathcal L_{\mathrm{SFT}}(\theta)-\eta\mathcal G(\theta)\}$.

\section{Theoretical Analysis}
\label{sec:theory}

We theoretically investigate how the proposed dual rewards enable unsupervised LMM adaptation. Specifically, we establish their equivalence to the adaptation policy gradient, compatibility separation, target-risk control, and group-relative gradient preservation. Proofs of all theorems and propositions are provided in Appendix~\ref{sec:proofs}.

\subsection{Dual-Reward Policy-Gradient Equivalence}

\begin{theorem}\label{thm:gradient}
\textbf{Dual-Reward Policy-Gradient Equivalence.}
Under the fixed-representation and regularity conditions in Appendix~\ref{sec:proof_gradient}, the objective in Eqn.~\eqref{eq:adapt_objective} satisfies
\begin{equation}
\footnotesize
\nabla_{\theta}\mathcal J_{\mathrm{adapt}}(\theta)
=\E\big[r_{\theta}(x_t,y_t)\nabla_{\theta}\log\pi_{\theta}(y_t\mid x_t)\big],
\label{eq:theorem_reward_equivalence}
\end{equation}
where the expectation is over $p_t(x_t)\pi_{\theta}(y_t\mid x_t)$ and $r_{\theta}=\lambda_Dr_D^{\theta}(B_D(x_t,y_t))+\lambda_Cr_C(B_C(x_t,y_t))$.
\end{theorem}

\noindent\textbf{Interpretation.}
Theorem~\ref{thm:gradient} establishes that the proposed rewards are not heuristic: their policy gradient exactly corresponds to optimizing the MMD-based adaptation objective. Specifically, $r_D$ guides target responses toward correct source behaviors, while $r_C$ favors compatible input--response relationships. Thus, source-derived feedback enables policy adaptation without target annotations or pseudo-label supervision. For a fixed reward at $\theta_0$, defining $\widetilde J(\theta;\theta_0)=\E_{p_t\pi_\theta}[r_{\theta_0}(x,y)]$ yields $\left.\nabla_{\theta}\widetilde J(\theta;\theta_0)\right|_{\theta=\theta_0}
=\nabla_{\theta}\mathcal J_{\mathrm{adapt}}(\theta_0)$. 
This establishes a locally consistent adaptation direction when the reward is refreshed with the policy.

\subsection{Compatibility Separation}

To characterize the compatibility reward, we define
\begin{equation}
\footnotesize
\begin{split}
\mathcal J_C(P)&=-\tfrac12\big[\MMD_C^2(P,P_{C,s}^+)-\MMD_C^2(P,P_{C,s}^-)\big],\\
\Delta_{+-}^2&=\MMD_C^2(P_{C,s}^+,P_{C,s}^-).
\end{split}
\label{eq:compatibility_functional}
\end{equation}

\begin{proposition}\label{prop:margin}
\textbf{Compatibility Separation Margin.}
The compatibility objective satisfies
\begin{equation}
\footnotesize
\mathcal J_C(P_{C,s}^+)-\mathcal J_C(P_{C,s}^-)=\Delta_{+-}^2,
\label{eq:compatibility_margin}
\end{equation}
which is strictly positive when the source-positive and source-negative kernel mean embeddings differ.
\end{proposition}

\noindent\textbf{Interpretation.}
Proposition~\ref{prop:margin} shows that $r_C$ introduces an explicit separation between compatible and incompatible source behaviors. This addresses a key limitation of distribution alignment: source-like responses may still contradict target visual evidence. 
By favoring input--response relationships supported by correct source pairs, $r_C$ complements $r_D$ and helps discourage incompatible target behaviors, provided these compatibility distinctions transfer across domains.

\subsection{Behavioral Target-Risk Bound}

We next establish when reducing behavioral discrepancy can improve target-risk control. Let $\ell^\star(\mathbf{z})$ denote a domain-invariant response-quality loss in the behavior space, with
\begin{equation}
R_t(\theta)=\E_{P_{D,t}^{\theta}}\ell^\star(\mathbf{z}),\qquad
R_s^+=\E_{P_{D,s}^+}\ell^\star(\mathbf{z}).
\label{eq:risks}
\end{equation}

\begin{theorem}\label{thm:risk}
\textbf{Behavioral Target-Risk Bound.}
Suppose $\ell^\star\in\mathcal H_D$ with $\|\ell^\star\|_{\mathcal H_D}\leq\Lambda$, under the behavior-sufficiency conditions in Appendix~\ref{sec:proof_risk}. Then
\begin{equation}
\footnotesize
R_t(\theta)\leq R_s^++\Lambda\MMD_D(P_{D,t}^{\theta},P_{D,s}^+).
\label{eq:risk_bound}
\end{equation}
\end{theorem}

\noindent\textbf{Interpretation.}
Theorem~\ref{thm:risk} establishes a theoretical connection between behavioral alignment and target performance. When $B_D$ preserves domain-invariant response-quality information, reducing MMD tightens the upper bound on target risk toward that of correct source behaviors. This explains the benefit of aligning \textit{correct multimodal behaviors} rather than marginal output distributions. 

\subsection{Group-Relative Gradient Preservation}
\label{sec:grpo_theory}

For a fixed target input $x_t$, independently sample $K\geq2$ responses from $\pi_\theta(\cdot\mid x_t)$. Let $r_k=r(x_t,y_k)$, $\mathbf{g}_k=\nabla_\theta\log\pi_\theta(y_k\mid x_t)$, and $A_k=r_k-K^{-1}\sum_jr_j$, where rewards are fixed independently of the sampled group.

\begin{proposition}\label{prop:group}
\textbf{Group-Relative Gradient Preservation.}
Under the conditions in Appendix~\ref{sec:proof_group},
\begin{equation}
\E\left[\frac1K\sum_{k=1}^K A_k\mathbf{g}_k\right]
=\frac{K-1}{K}\E[r_1\mathbf{g}_1].
\label{eq:grpo_direction}
\end{equation}
Thus, group mean centering preserves the expected policy-gradient direction up to a positive factor of $(K-1)/K$.
\end{proposition}

\noindent\textbf{Interpretation.}
For an unlabeled target question, adaptation must distinguish useful candidate responses without knowing the correct answer. Group mean centering favors candidates with stronger domain-alignment and compatibility feedback relative to the alternatives. Proposition~\ref{prop:group} shows that this comparison preserves the expected adaptation-gradient direction, up to the positive factor $(K-1)/K$. Thus, relative feedback retains the learning signal derived from the MMD objective: it guides target-policy updates using source-supported behavior without assigning a target pseudo-label or learning a value critic.

\section{Experiments}
\label{sec:exp}

\begin{table*}[t]
\centering
\caption{\textbf{Comparison Across Multimodal Domain Shifts.} Accuracy (\%) across three backbones. Left: Three VQA/OCR transfers. Right: each MLLM target uses the other four domains as labeled sources. (SFT: Supervised Fine-tuning). 
}
\label{tab:main}
\vspace{-3mm}
\footnotesize
\renewcommand{\arraystretch}{0.9}
\resizebox{0.98\linewidth}{!}{
\begin{tabular}{l|ccc|ccccc}
\hline
 & \multicolumn{3}{c|}{VQA and OCR Transfers} & \multicolumn{5}{c}{Heterogeneous Multi-Source Transfer} \\
Method & VQAv2 $\to$ VizWiz & OCR-VQA $\to$ TextVQA & TextVQA $\to$ DocVQA & \makecell{Autonomous\\Driving} & Finance & Medical & \makecell{Remote\\Sensing} & Science \\
\hline
\multicolumn{9}{c}{\textbf{Qwen2.5-VL-3B}} \\
\hline
Pretrained            & 60.93                      & 63.88                         & 88.51                        & 61.82              & 65.88          & 67.16          & 71.34          & 63.17          \\
Source-only SFT       & 60.82                      & 64.85                         & 87.68                        & 61.94              & 65.30          & 68.42          & 72.44          & 65.57          \\
Self-training         & 61.57                      & 66.98                         & 89.08                        & 64.43              & 67.45          & 69.53          & 73.57          & 67.20          \\
Entropy Minimization~\cite{vu2019advent}  & 59.55                      & 65.29                         & 86.73                        & 61.96              & 66.25          & 68.21          & 72.01          & 66.23          \\
Direct Feature MMD~\cite{long2015learning}    & 60.05                      & 65.42                         & 89.00                        & 63.42              & 66.20          & 69.83          & 72.69          & 66.24          \\
Adversarial Alignment~\cite{tzeng2017adversarial} & 59.90                      & 65.66                         & 86.80                        & 61.95              & 66.71          & 69.03          & 72.39          & 65.21          \\
\method                  & \textbf{66.15}             & \textbf{70.86}                & \textbf{93.02}               & \textbf{68.03}     & \textbf{71.90} & \textbf{73.77} & \textbf{77.61} & \textbf{71.08} \\

\hline
\multicolumn{9}{c}{\textbf{Qwen3-VL-4B}} \\
\hline
Pretrained            & 62.70                      & 66.49                         & 90.17                        & 63.01              & 66.89          & 69.48          & 73.97          & 66.55          \\
Source-only SFT       & 61.66                      & 67.14                         & 88.91                        & 63.74              & 68.35          & 70.77          & 74.64          & 66.83          \\
Self-training         & 64.46                      & 68.73                         & 90.66                        & 65.04              & 70.13          & 71.93          & 75.61          & 68.33          \\
Entropy Minimization~\cite{vu2019advent}  & 62.30                      & 68.86                         & 87.74                        & 64.97              & 68.54          & 71.05          & 75.52          & 67.63          \\
Direct Feature MMD~\cite{long2015learning}    & 63.58                      & 67.82                         & 89.49                        & 66.21              & 69.19          & 71.76          & 74.81          & 68.33          \\
Adversarial Alignment~\cite{tzeng2017adversarial} & 62.58                      & 68.30                         & 89.46                        & 64.87              & 69.95          & 71.46          & 75.39          & 68.83          \\
\method                  & \textbf{68.77}             & \textbf{73.08}                & \textbf{94.09}               & \textbf{70.55}     & \textbf{74.46} & \textbf{76.74} & \textbf{80.38} & \textbf{73.78} \\
\hline
\multicolumn{9}{c}{\textbf{Qwen3-VL-8B}} \\
\hline
Pretrained            & 65.14                      & 69.87                         & 92.99                        & 66.05              & 69.67          & 72.55          & 76.52          & 69.59          \\
Source-only SFT       & 65.00                      & 70.32                         & 88.85                        & 66.77              & 70.54          & 73.97          & 77.86          & 69.00          \\
Self-training         & 65.79                      & 71.75                         & 90.55                        & 68.14              & 73.08          & 75.00          & 78.02          & 71.77          \\
Entropy Minimization~\cite{vu2019advent}  & 65.65                      & 71.49                         & 88.77                        & 67.13              & 70.73          & 74.14          & 77.89          & 69.52          \\
Direct Feature MMD~\cite{long2015learning}    & 66.58                      & 70.61                         & 90.44                        & 68.41              & 72.70          & 73.14          & 77.88          & 70.58          \\
Adversarial Alignment~\cite{tzeng2017adversarial} & 66.22                      & 71.10                         & 90.12                        & 68.50              & 70.75          & 74.45          & 77.46          & 71.21          \\
\method                  & \textbf{70.93}             & \textbf{75.77}                & \textbf{95.51}               & \textbf{72.89}     & \textbf{77.46} & \textbf{78.67} & \textbf{82.54} & \textbf{76.08} \\
\hline 
\end{tabular}
}
\vspace{-4mm}
\end{table*}

\subsection{Benchmarks, Metrics, and Implementation}
\label{sec:benchmarks}
\label{sec:exp_setup}

We evaluate \method across different domain shifts in visual evidence, text understanding, and specialized knowledge.

\vspace{1mm}
\noindent\textbf{General VQA: VQAv2$\rightarrow$VizWiz.}
Transferring from curated natural images~\cite{goyal2017making} to photographs captured by blind users~\cite{gurari2018vizwiz}, this benchmark evaluates adaptation to challenging visual conditions, where limited evidence may lead to unanswerable questions.

\vspace{1mm}
\noindent\textbf{OCR Transfer: OCR-VQA$\rightarrow$TextVQA.}
Transferring from book-cover OCR~\cite{chen2024coin} to scene-text understanding~\cite{singh2019towards}, this benchmark examines whether text-reading capabilities generalize across visual contexts while preserving answer grounding. Target OCR hints are removed.

\vspace{1mm}
\noindent\textbf{Document Transfer: TextVQA$\rightarrow$DocVQA.}
This benchmark evaluates the transfer of scene-text understanding to structured document layouts, requiring adaptation to different textual arrangements. Results are development-only.

\vspace{1mm}
\noindent\textbf{Heterogeneous Multi-Source Transfer.}
MLLM~\cite{zhao2025mllm} spans five specialized domains. By adapting from four labeled domains to an unseen unlabeled domain, we examine whether diverse source knowledge supports transfer without introducing incompatible response behaviors.

\vspace{1mm}
\noindent\textbf{Implementation.}
We use Qwen2.5-VL-3B~\cite{bai2025qwen2}, Qwen3-VL-4B, and Qwen3-VL-8B \cite{bai2025qwen3} for the main comparisons. 
We report the Accuracy metric in our experiments. 
We optimize rank-32 LoRA adapters using AdamW with learning rate {2e-5}, and effective batch size 192.
The size of each behavior bank ($\mathcal S_D^+,\mathcal S_C^+$, and $\mathcal S_C^-$) is $512$.
We use 12 NVIDIA L40S in our experiments. Unless otherwise stated, we use $K=8$, $\lambda_D=\lambda_C=\eta=1$, KL weight $\beta=0.01$, $\varepsilon=0.2$, and Gaussian RBF MMD kernel.

\subsection{Comparison with Existing Methods}
\label{sec:baselines}

We compare with the pretrained backbone, Source-only SFT, Self-training, Entropy Minimization \cite{vu2019advent}, Direct Feature MMD \cite{long2015learning}, and adversarial alignment \cite{tzeng2017adversarial}. 

\vspace{1mm}
\noindent\textbf{VQAv2$\rightarrow$VizWiz.}
Table~\ref{tab:main} shows that \method achieves 66.15\%, 68.77\%, and 70.93\% Accuracy with Qwen2.5-VL-3B, Qwen3-VL-4B, and Qwen3-VL-8B. These results exceed the strongest comparator for each backbone by 4.58\%, 4.31\%, and 4.35\%. SFT falls below the pretrained model, indicating that additional source supervision alone does not resolve this shift. Our performance gains support adapting the response policy using the target observations when image and question context differ from the source.

\vspace{1mm}
\noindent\textbf{OCR-VQA$\rightarrow$TextVQA.}
On scene-text questions, \method obtains 70.86\%, 73.08\%, and 75.77\% Accuracy across the three backbones, improving over the strongest respective comparators by 3.88\%, 4.22\%, and 4.02\%. In particular, Qwen3-VL-4B reaches 73.08\%, compared with 68.86\% for entropy minimization and 68.73\% for self-training. These results indicate that our approach supports transfer of source text-reading capabilities to new visual and question contexts beyond confidence-based or pseudo-response supervision.

\vspace{1mm}
\noindent\textbf{TextVQA$\rightarrow$DocVQA.}
\method achieves 93.02\%, 94.09\%, and 95.51\% Accuracy across the three backbones. Source-only SFT reduces Accuracy relative to the pretrained models, whereas \method improves over both references. For Qwen3-VL-8B, the pretrained backbone is the strongest comparator at 92.99\%; \method improves it by 2.52 points. This comparison shows that adaptation can build on existing document-understanding capability even when source-only tuning degrades it. These results use DocVQA development data and remain development-only evidence.

\vspace{1mm}
\noindent\textbf{Heterogeneous Multi-Source Transfer.}
Table~\ref{tab:main} further evaluates transfer from four MLLM source domains to the held-out fifth domain. With Qwen3-VL-4B, \method achieves 70.55\% on Autonomous Driving, 74.46\% on Finance, 76.74\% on Medical, 80.38\% on Remote Sensing, and 73.78\% on Science. These scores exceed prior adaptation methods by 4.34\%, 4.33\%, 4.81\%, 4.77\%, and 4.95\%, respectively. 
\method also ranks first in every held-out domain.
Thus, the benefit extends to heterogeneous source supervision and is observed across all five held-out domains.

\subsection{Ablation Study}
\label{sec:ablations}

All ablations use Qwen3-VL-4B on VQAv2$\rightarrow$VizWiz, OCR-VQA$\rightarrow$TextVQA, and TextVQA$\rightarrow$DocVQA.

\vspace{1mm}
\noindent\textbf{Effectiveness of Dual Domain Feedback.}
Table~\ref{tab:reward} shows that the combined reward achieves 68.77\%, 73.08\%, and 94.09\% Accuracy. Although $r_D$ alone outperforms $r_C$ on all three transfers, adding $r_C$ to $r_D$ improves Accuracy by 1.39\%, 2.08\%, and 2.27\%. Conversely, adding $r_D$ to $r_C$ improves it by 3.33\%, 3.33, and 3.56\%. Our results identify domain feedback as the stronger reward signal while showing that compatibility provides complementary gains. 
\begin{table}[t]
\centering
\caption{\textbf{Effectiveness of Dual Domain Feedback (Accuracy).} 
}
\vspace{-3mm}
\label{tab:reward}
\footnotesize
\setlength{\tabcolsep}{5pt}
\begin{tabular}{@{}l|cccc@{}}
\hline
Transfer & Pretrained & $r_D$ & $r_C$ & \textbf{\boldmath $r_D+r_C$} \\
\hline
VQAv2 $\to$ VizWiz & 62.70 & 67.38 & 65.44 & \textbf{68.77} \\
OCR-VQA $\to$ TextVQA & 66.49 & 71.00 & 69.75 & \textbf{73.08} \\
TextVQA $\to$ DocVQA & 90.17 & 91.82 & 90.53 & \textbf{94.09} \\
\hline
\end{tabular}
\vspace{-4mm}
\end{table}

\vspace{1mm}
\noindent\textbf{Effectiveness of Behavior Representations.}
Table~\ref{tab:representation} evaluates the information retained by each behavior map. Replacing contextual $B_D$ features with response-text-only features reduces Accuracy by 1.96\%, 1.46\%, and 0.39\%. Removing the product and difference interactions from $B_C$ reduces it by 2.62\%, 1.14\%, and 1.18\%. The full representation performs best on all three transfers, supporting the use of multimodal context for domain comparison and input--response interactions for compatibility feedback.
\begin{table}[!b]
\centering
\vspace{-4mm}
\caption{\textbf{Effectiveness of Behavior Representations.} 
}
\vspace{-3mm}
\label{tab:representation}
\footnotesize
\setlength{\tabcolsep}{4pt}
\begin{tabular}{@{}l|ccc@{}}
\hline
Transfer & \makecell{\textbf{Full features}\\\textbf{(ours)}} & \makecell{$B_D$:\\text-only} & \makecell{$B_C$:\\no interactions} \\
\hline
VQAv2 $\to$ VizWiz & \textbf{68.77} & 66.81 & 66.15 \\
OCR-VQA $\to$ TextVQA & \textbf{73.08} & 71.62 & 71.94 \\
TextVQA $\to$ DocVQA & \textbf{94.09} & 93.70 & 92.91 \\
\hline
\end{tabular}
\end{table}

\vspace{1mm}
\noindent\textbf{Effectiveness of the Kernel.}
Table~\ref{tab:kernel} compares linear and Gaussian RBF MMD. The RBF kernel improves Accuracy by 1.28\%, 0.15\%, and 1.01\%. Linear MMD compares mean behavior features, whereas RBF MMD captures differences beyond their first moments. The results favor the nonlinear comparison, although the small TextVQA gap indicates that its benefit varies across domain shifts.
\begin{table}[t]
\centering
\caption{\textbf{Effectiveness of Distribution Discrepancy.} 
}
\vspace{-3mm}
\label{tab:kernel}
\footnotesize
\setlength{\tabcolsep}{4pt}
\begin{tabular}{@{}l|cc@{}}
\hline
Transfer & Linear MMD & \textbf{Gaussian RBF MMD (ours)} \\
\hline
VQAv2 $\to$ VizWiz & 67.49 & \textbf{68.77} \\
OCR-VQA $\to$ TextVQA & 72.93 & \textbf{73.08} \\
TextVQA $\to$ DocVQA & 93.08 & \textbf{94.09} \\
\hline
\end{tabular}
\vspace{-3mm}
\end{table}

\vspace{1mm}
\noindent\textbf{Effectiveness of Group-Relative Optimization.}
Table~\ref{tab:grpo} varies group size $K$. Increasing $K$ from 2 to the default 8 improves Accuracy by 3.11\%, 2.19\%, and 2.55\%. $K=16$ yields the highest scores, adding 0.19\%, 0.96\%, and 0.85\% over $K=8$.
We use $K=8$ to balance performance and computation, as increasing to $K=16$ doubles the number of generated candidates but improves accuracy by less than one percentage point on each benchmark.
\begin{table}[t]
\centering
\caption{\textbf{Effectiveness of Group-Relative Optimization.} 
}
\vspace{-3mm}
\label{tab:grpo}
\footnotesize
\setlength{\tabcolsep}{7pt}
\begin{tabular}{@{}l|cccc@{}}
\hline
Transfer & $K=2$ & $K=4$ & $K=8$ & $K=16$ \\
\hline
VQAv2 $\to$ VizWiz & 65.66 & 67.00 & 68.77 & \textbf{68.96} \\
OCR-VQA $\to$ TextVQA & 70.89 & 72.17 & 73.08 & \textbf{74.04} \\
TextVQA $\to$ DocVQA & 91.54 & 93.22 & 94.09 & \textbf{94.94} \\
\hline
\end{tabular}
\vspace{-4mm}
\end{table}

\vspace{1mm}
\noindent\textbf{Effectiveness of Reward and Adaptation Weights.}
Table~\ref{tab:weights} examines five configurations. 
Halving $\lambda_D$ reduces Accuracy by 1.71--2.07\%, whereas halving $\lambda_C$ reduces it by 0.71--1.07\%, consistent with the stronger contribution of domain feedback in Table~\ref{tab:reward}. Changing $\eta$ to 0.5 or 2 also lowers Accuracy, although TextVQA changes by only 0.08 points at $\eta=0.5$. 
Our experimental results support our choice for the hyperparameters.
\begin{table}[b]
\centering
\vspace{-3mm}
\caption{\textbf{Effectiveness of Reward and Adaptation Weights.} 
}
\vspace{-3mm}
\label{tab:weights}
\footnotesize
\setlength{\tabcolsep}{6pt}
\begin{tabular}{@{}l|ccc|cc@{}}
\hline
\makecell[c]{$\lambda_D$} & \textbf{1.0} & 1.0 & 0.5 & 1.0 & 1.0 \\
\makecell[c]{$\lambda_C$} & \textbf{1.0} & 0.5 & 1.0 & 1.0 & 1.0 \\
\makecell[c]{$\eta$} & \textbf{1.0} & 1.0 & 1 & 0.5 & 2.0 \\
\hline
VQAv2 $\to$ VizWiz & \textbf{68.77} & 67.89 & 66.89 & 67.27 & 67.84 \\
OCR-VQA $\to$ TextVQA & \textbf{73.08} & 72.01 & 71.01 & 73.00 & 72.72 \\
TextVQA $\to$ DocVQA & \textbf{94.09} & 93.38 & 92.38 & 93.10 & 93.49 \\
\hline
\end{tabular}
\end{table}

\vspace{1mm}
\noindent\textbf{Generalization Across LMMs.}
Our results in Table~\ref{tab:main} also assess backbone generalization. \method obtains the highest Accuracy in all 24 backbone--scenario combinations, with gains of 2.52--4.95\% over the strongest comparator in each setting. Averaged equally across the eight scenarios, its Accuracy is 74.05\%, 76.48\%, and 78.73\% for the three backbones. The improvements therefore persist across the tested Qwen-VL generations and model sizes.

\section{Conclusions and Limitations}
\label{sec:concl}

\noindent\textbf{Conclusions.}
This work has presented \method, an UDA framework that derives sequence-level rewards for LMMs from explicit MMD objectives. The domain discrepancy reward guides target behavior toward correct source behavior, while the compatibility reward discourages input-inconsistent alignment. These analytical signals enable policy optimization without target annotations or learned reward and value models. Our theoretical analysis connects the rewards to the adaptation gradient and establishes target-risk control under behavior sufficiency. Across eight UDA scenarios and three Qwen-VL backbones, \method outperforms prior methods. Ablations further demonstrate the complementary benefits of the two rewards and the importance of contextual and relational behavior representations.

\noindent\textbf{Limitations.}
Although we adopted learning hyperparameters aligned with theoretical analysis, this choice introduces certain limitations. Our feedback depends on the reference representation and source negatives capturing compatibility distinctions that transfer to the target domain. Severe semantic shifts, missing knowledge, or ambiguous negatives can weaken this signal.
Multiple response rollouts and reference-model encoding introduce computational overhead.
Our method is only evaluated on the image-based tasks and three Qwen-VL backbones.

{\small
\bibliographystyle{ieeenat_fullname}
\bibliography{references}

\begin{thebibliography}{48}
\providecommand{\natexlab}[1]{#1}
\providecommand{\url}[1]{\texttt{#1}}
\expandafter\ifx\csname urlstyle\endcsname\relax
  \providecommand{\doi}[1]{doi: #1}\else
  \providecommand{\doi}{doi: \begingroup \urlstyle{rm}\Url}\fi

\bibitem[Araslanov and Roth(2021)]{araslanov2021dasac}
Nikita Araslanov and Stefan Roth.
\newblock Self-supervised augmentation consistency for adapting semantic segmentation.
\newblock In \emph{The IEEE/CVF Conference on Computer Vision and Pattern Recognition (CVPR)}, 2021.

\bibitem[Askell et~al.(2021)Askell, Bai, Chen, Drain, Ganguli, Henighan, Jones, Joseph, Mann, DasSarma, et~al.]{askell2021general}
Amanda Askell, Yuntao Bai, Anna Chen, Dawn Drain, Deep Ganguli, Tom Henighan, Andy Jones, Nicholas Joseph, Ben Mann, Nova DasSarma, et~al.
\newblock A general language assistant as a laboratory for alignment.
\newblock \emph{arXiv}, 2021.

\bibitem[Bai et~al.(2023)Bai, Bai, Chu, Cui, Dang, Deng, Fan, Ge, Han, Huang, et~al.]{bai2023qwen}
Jinze Bai, Shuai Bai, Yunfei Chu, Zeyu Cui, Kai Dang, Xiaodong Deng, Yang Fan, Wenbin Ge, Yu Han, Fei Huang, et~al.
\newblock Qwen technical report.
\newblock \emph{arXiv}, 2023.

\bibitem[Bai et~al.(2025{\natexlab{a}})Bai, Cai, Chen, Chen, Chen, Cheng, Deng, Ding, Gao, Ge, et~al.]{bai2025qwen3}
Shuai Bai, Yuxuan Cai, Ruizhe Chen, Keqin Chen, Xionghui Chen, Zesen Cheng, Lianghao Deng, Wei Ding, Chang Gao, Chunjiang Ge, et~al.
\newblock Qwen3-vl technical report.
\newblock \emph{arXiv preprint arXiv:2511.21631}, 2025{\natexlab{a}}.

\bibitem[Bai et~al.(2025{\natexlab{b}})Bai, Chen, Liu, Wang, Ge, Song, Dang, Wang, Wang, Tang, et~al.]{bai2025qwen2}
Shuai Bai, Keqin Chen, Xuejing Liu, Jialin Wang, Wenbin Ge, Sibo Song, Kai Dang, Peng Wang, Shijie Wang, Jun Tang, et~al.
\newblock Qwen2.5-vl technical report.
\newblock \emph{arXiv}, 2025{\natexlab{b}}.

\bibitem[Chen et~al.(2024)Chen, Zhu, Luo, Shen, Song, and Gao]{chen2024coin}
Cheng Chen, Junchen Zhu, Xu Luo, Heng~T Shen, Jingkuan Song, and Lianli Gao.
\newblock Coin: A benchmark of continual instruction tuning for multimodel large language models.
\newblock \emph{Advances in Neural Information Processing Systems}, 37:\penalty0 57817--57840, 2024.

\bibitem[Chen et~al.(2018)Chen, Li, and Van~Gool]{chen2018CVPR}
Yuhua Chen, Wen Li, and Luc Van~Gool.
\newblock Road: Reality oriented adaptation for semantic segmentation of urban scenes.
\newblock In \emph{The IEEE/CVF Conference on Computer Vision and Pattern Recognition (CVPR)}, 2018.

\bibitem[Deitke et~al.(2025)Deitke, Clark, Lee, Tripathi, Yang, Park, Salehi, Muennighoff, Lo, Soldaini, et~al.]{deitke2025molmo}
Matt Deitke, Christopher Clark, Sangho Lee, Rohun Tripathi, Yue Yang, Jae~Sung Park, Mohammadreza Salehi, Niklas Muennighoff, Kyle Lo, Luca Soldaini, et~al.
\newblock Molmo and pixmo: Open weights and open data for state-of-the-art vision-language models.
\newblock In \emph{Proceedings of the Computer Vision and Pattern Recognition Conference}, pages 91--104, 2025.

\bibitem[Ganin and Lempitsky(2015)]{ganin2015unsupervised}
Yaroslav Ganin and Victor Lempitsky.
\newblock Unsupervised domain adaptation by backpropagation.
\newblock In \emph{The International Conference on Machine Learning (ICML)}, 2015.

\bibitem[Goyal et~al.(2017)Goyal, Khot, Summers-Stay, Batra, and Parikh]{goyal2017making}
Yash Goyal, Tejas Khot, Douglas Summers-Stay, Dhruv Batra, and Devi Parikh.
\newblock Making the v in vqa matter: Elevating the role of image understanding in visual question answering.
\newblock In \emph{Proceedings of the IEEE conference on computer vision and pattern recognition}, pages 6904--6913, 2017.

\bibitem[Gurari et~al.(2018)Gurari, Li, Stangl, Guo, Lin, Grauman, Luo, and Bigham]{gurari2018vizwiz}
Danna Gurari, Qing Li, Abigale~J Stangl, Anhong Guo, Chi Lin, Kristen Grauman, Jiebo Luo, and Jeffrey~P Bigham.
\newblock Vizwiz grand challenge: Answering visual questions from blind people.
\newblock In \emph{Proceedings of the IEEE conference on computer vision and pattern recognition}, pages 3608--3617, 2018.

\bibitem[Hong et~al.(2018)Hong, Wang, Yang, and Yuan]{hong2018CVPR}
Weixiang Hong, Zhenzhen Wang, Ming Yang, and Junsong Yuan.
\newblock Conditional generative adversarial network for structured domain adaptation.
\newblock In \emph{The IEEE/CVF Conference on Computer Vision and Pattern Recognition (CVPR)}, 2018.

\bibitem[Hoyer et~al.(2022{\natexlab{a}})Hoyer, Dai, and Van~Gool]{hoyer2022daformer}
Lukas Hoyer, Dengxin Dai, and Luc Van~Gool.
\newblock {DAFormer}: Improving network architectures and training strategies for domain-adaptive semantic segmentation.
\newblock In \emph{The IEEE/CVF Conference on Computer Vision and Pattern Recognition (CVPR)}, 2022{\natexlab{a}}.

\bibitem[Hoyer et~al.(2022{\natexlab{b}})Hoyer, Dai, and Van~Gool]{hoyer2022hrda}
Lukas Hoyer, Dengxin Dai, and Luc Van~Gool.
\newblock {HRDA}: Context-aware high-resolution domain-adaptive semantic segmentation.
\newblock In \emph{The European Conference on Computer Vision (ECCV)}, 2022{\natexlab{b}}.

\bibitem[Hoyer et~al.(2023)Hoyer, Dai, Wang, and Van~Gool]{hoyer2023mic}
Lukas Hoyer, Dengxin Dai, Haoran Wang, and Luc Van~Gool.
\newblock Mic: Masked image consistency for context-enhanced domain adaptation.
\newblock In \emph{The IEEE/CVF Conference on Computer Vision and Pattern Recognition (CVPR)}, pages 11721--11732, 2023.

\bibitem[Hu et~al.(2022)Hu, Shen, Wallis, Allen-Zhu, Li, Wang, Wang, Chen, et~al.]{hu2022lora}
Edward~J Hu, Yelong Shen, Phillip Wallis, Zeyuan Allen-Zhu, Yuanzhi Li, Shean Wang, Lu Wang, Weizhu Chen, et~al.
\newblock Lora: Low-rank adaptation of large language models.
\newblock \emph{ICLR}, 1\penalty0 (2):\penalty0 3, 2022.

\bibitem[Li et~al.(2022)Li, Li, Xiong, and Hoi]{li2022blip}
Junnan Li, Dongxu Li, Caiming Xiong, and Steven Hoi.
\newblock Blip: Bootstrapping language-image pre-training for unified vision-language understanding and generation.
\newblock In \emph{International Conference on Machine Learning (ICML)}, pages 12888--12900. PMLR, 2022.

\bibitem[Li et~al.(2023)Li, Li, Savarese, and Hoi]{li2023blip}
Junnan Li, Dongxu Li, Silvio Savarese, and Steven Hoi.
\newblock Blip-2: Bootstrapping language-image pre-training with frozen image encoders and large language models.
\newblock In \emph{International conference on machine learning}, pages 19730--19742. PMLR, 2023.

\bibitem[Liu et~al.(2024{\natexlab{a}})Liu, Li, Li, and Lee]{liu2024improved}
Haotian Liu, Chunyuan Li, Yuheng Li, and Yong~Jae Lee.
\newblock Improved baselines with visual instruction tuning.
\newblock In \emph{The IEEE/CVF Conference on Computer Vision and Pattern Recognition (CVPR)}, pages 26296--26306, 2024{\natexlab{a}}.

\bibitem[Liu et~al.(2024{\natexlab{b}})Liu, Li, Li, Li, Zhang, Shen, and Lee]{liu2024llavanext}
Haotian Liu, Chunyuan Li, Yuheng Li, Bo Li, Yuanhan Zhang, Sheng Shen, and Yong~Jae Lee.
\newblock Llava-next: Improved reasoning, ocr, and world knowledge, 2024{\natexlab{b}}.

\bibitem[Liu et~al.(2024{\natexlab{c}})Liu, Li, Wu, and Lee]{liu2024visual}
Haotian Liu, Chunyuan Li, Qingyang Wu, and Yong~Jae Lee.
\newblock Visual instruction tuning.
\newblock \emph{Advances in neural information processing systems}, 36, 2024{\natexlab{c}}.

\bibitem[Long et~al.(2015)Long, Cao, Wang, and Jordan]{long2015learning}
Mingsheng Long, Yue Cao, Jianmin Wang, and Michael~I Jordan.
\newblock Learning transferable features with deep adaptation networks.
\newblock In \emph{The International Conference on Machine Learning (ICML)}, 2015.

\bibitem[Murez et~al.(2018)Murez, Kolouri, Kriegman, Ramamoorthi, and Kim]{murez2018CVPR}
Zak Murez, Soheil Kolouri, David Kriegman, Ravi Ramamoorthi, and Kyungnam Kim.
\newblock Image to image translation for domain adaptation.
\newblock In \emph{The IEEE/CVF Conference on Computer Vision and Pattern Recognition (CVPR)}, 2018.

\bibitem[Nguyen et~al.(2024)Nguyen, Truong, Nguyen, Dowling, Li, and Luu]{nguyen2024insect}
Hoang-Quan Nguyen, Thanh-Dat Truong, Xuan~Bac Nguyen, Ashley Dowling, Xin Li, and Khoa Luu.
\newblock Insect-foundation: A foundation model and large-scale 1m dataset for visual insect understanding.
\newblock In \emph{Proceedings of the IEEE/CVF Conference on Computer Vision and Pattern Recognition}, pages 21945--21955, 2024.

\bibitem[Pan et~al.(2020)Pan, Shin, Rameau, Lee, and Kweon]{pan2020unsupervised}
Fei Pan, Inkyu Shin, Francois Rameau, Seokju Lee, and In~So Kweon.
\newblock Unsupervised intra-domain adaptation for semantic segmentation through self-supervision.
\newblock In \emph{The IEEE/CVF Conference on Computer Vision and Pattern Recognition (CVPR)}, 2020.

\bibitem[Rafailov et~al.(2023)Rafailov, Sharma, Mitchell, Manning, Ermon, and Finn]{rafailov2023direct}
Rafael Rafailov, Archit Sharma, Eric Mitchell, Christopher~D Manning, Stefano Ermon, and Chelsea Finn.
\newblock Direct preference optimization: Your language model is secretly a reward model.
\newblock \emph{Advances in neural information processing systems}, 36:\penalty0 53728--53741, 2023.

\bibitem[Schulman et~al.(2017)Schulman, Wolski, Dhariwal, Radford, and Klimov]{schulman2017proximal}
John Schulman, Filip Wolski, Prafulla Dhariwal, Alec Radford, and Oleg Klimov.
\newblock Proximal policy optimization algorithms.
\newblock \emph{arXiv}, 2017.

\bibitem[Shao et~al.(2024)Shao, Wang, Zhu, Xu, Song, Bi, Zhang, Zhang, Li, Wu, and Guo]{shao2024deepseekmath}
Zhihong Shao, Peiyi Wang, Qihao Zhu, Runxin Xu, Junxiao Song, Xiao Bi, Haowei Zhang, Mingchuan Zhang, Y.~K. Li, Y. Wu, and Daya Guo.
\newblock {DeepSeekMath}: Pushing the limits of mathematical reasoning in open language models.
\newblock \emph{arXiv preprint arXiv:2402.03300}, 2024.

\bibitem[Singh et~al.(2019)Singh, Natarajan, Shah, Jiang, Chen, Batra, Parikh, and Rohrbach]{singh2019towards}
Amanpreet Singh, Vivek Natarajan, Meet Shah, Yu Jiang, Xinlei Chen, Dhruv Batra, Devi Parikh, and Marcus Rohrbach.
\newblock Towards vqa models that can read.
\newblock In \emph{Proceedings of the IEEE/CVF conference on computer vision and pattern recognition}, pages 8317--8326, 2019.

\bibitem[Truong et~al.(2021)Truong, Duong, Le, Phung, Rainwater, and Luu]{truong2021bimal}
Thanh-Dat Truong, Chi~Nhan Duong, Ngan Le, Son~Lam Phung, Chase Rainwater, and Khoa Luu.
\newblock Bimal: Bijective maximum likelihood approach to domain adaptation in semantic scene segmentation.
\newblock In \emph{Proceedings of the IEEE/CVF International Conference on Computer Vision}, pages 8548--8557, 2021.

\bibitem[Truong et~al.(2022)Truong, Chappa, Nguyen, Le, Dowling, and Luu]{truong2022otadapt}
Thanh-Dat Truong, Ravi Teja~Nvs Chappa, Xuan-Bac Nguyen, Ngan Le, Ashley~PG Dowling, and Khoa Luu.
\newblock Otadapt: Optimal transport-based approach for unsupervised domain adaptation.
\newblock In \emph{2022 26th International Conference on Pattern Recognition (ICPR)}, pages 2850--2856. IEEE, 2022.

\bibitem[Truong et~al.(2023)Truong, Le, Raj, Cothren, and Luu]{truong2023fredom}
Thanh-Dat Truong, Ngan Le, Bhiksha Raj, Jackson Cothren, and Khoa Luu.
\newblock Fredom: Fairness domain adaptation approach to semantic scene understanding.
\newblock In \emph{IEEE/CVF Computer Vision and Pattern Recognition (CVPR)}, 2023.

\bibitem[Truong et~al.(2026{\natexlab{a}})Truong, Pandey, Churchill, Cothren, Savvides, and Luu]{truong2026mpo}
Thanh-Dat Truong, Sankalp Pandey, Hugh Churchill, Jackson Cothren, Marios Savvides, and Khoa Luu.
\newblock Agentic multi-turn reasoning: A fairness approach.
\newblock In \emph{NeurIPS}, 2026{\natexlab{a}}.

\bibitem[Truong et~al.(2026{\natexlab{b}})Truong, Tran, Cothren, Raj, and Luu]{truong2026phi}
Thanh-Dat Truong, Huu-Thien Tran, Jackson Cothren, Bhiksha Raj, and Khoa Luu.
\newblock $\phi$-dpo: Fairness direct preference optimization approach to continual learning in large multimodal models.
\newblock In \emph{IEEE/CVF Computer Vision and Pattern Recognition (CVPR)}, 2026{\natexlab{b}}.

\bibitem[Tsai et~al.(2018)Tsai, Hung, Schulter, Sohn, Yang, and Chandraker]{tsai2018learning}
Yi-Hsuan Tsai, Wei-Chih Hung, Samuel Schulter, Kihyuk Sohn, Ming-Hsuan Yang, and Manmohan Chandraker.
\newblock Learning to adapt structured output space for semantic segmentation.
\newblock In \emph{The IEEE/CVF Conference on Computer Vision and Pattern Recognition (CVPR)}, 2018.

\bibitem[Tzeng et~al.(2017)Tzeng, Hoffman, Saenko, and Darrell]{tzeng2017adversarial}
Eric Tzeng, Judy Hoffman, Kate Saenko, and Trevor Darrell.
\newblock Adversarial discriminative domain adaptation.
\newblock In \emph{The IEEE/CVF Conference on Computer Vision and Pattern Recognition (CVPR)}, 2017.

\bibitem[Vu et~al.(2019)Vu, Jain, Bucher, Cord, and P{\'e}rez]{vu2019advent}
Tuan-Hung Vu, Himalaya Jain, Maxime Bucher, Matthieu Cord, and Patrick P{\'e}rez.
\newblock Advent: Adversarial entropy minimization for domain adaptation in semantic segmentation.
\newblock In \emph{The IEEE/CVF Conference on Computer Vision and Pattern Recognition (CVPR)}, 2019.

\bibitem[Wang et~al.(2024)Wang, Zhou, Huang, Xu, Zhang, Poon, and Chen]{wang2024mdpo}
Fei Wang, Wenxuan Zhou, James~Y Huang, Nan Xu, Sheng Zhang, Hoifung Poon, and Muhao Chen.
\newblock mdpo: Conditional preference optimization for multimodal large language models.
\newblock \emph{arXiv}, 2024.

\bibitem[Weng et~al.(2025)Weng, Zhang, Meng, Zhu, Liu, and Yuan]{Weng_2025_WACV}
Weixi Weng, Rui Zhang, Xiaojun Meng, Jieming Zhu, Qun Liu, and Chun Yuan.
\newblock Unsupervised domain adaptive visual question answering in the era of multi-modal large language models.
\newblock In \emph{Proceedings of the Winter Conference on Applications of Computer Vision (WACV)}, pages 6248--6258, 2025.

\bibitem[Wu et~al.(2018)Wu, Han, Lin, Gokhan~Uzunbas, Goldstein, Nam~Lim, and Davis]{wu2018dcan}
Zuxuan Wu, Xintong Han, Yen-Liang Lin, Mustafa Gokhan~Uzunbas, Tom Goldstein, Ser Nam~Lim, and Larry~S. Davis.
\newblock {DCAN}: Dual channel-wise alignment networks for unsupervised scene adaptation.
\newblock In \emph{European Conference on Computer Vision (ECCV)}, 2018.

\bibitem[Yan et~al.(2017)Yan, Ding, Li, Wang, Xu, and Zuo]{yan2017mind}
Hongliang Yan, Yukang Ding, Peihua Li, Qilong Wang, Yong Xu, and Wangmeng Zuo.
\newblock Mind the class weight bias: Weighted maximum mean discrepancy for unsupervised domain adaptation.
\newblock In \emph{The IEEE/CVF Conference on Computer Vision and Pattern Recognition (CVPR)}, 2017.

\bibitem[Yan et~al.(2021)Yan, Yu, Qin, Wu, Han, and Cui]{yan2021pixellevel}
Zizheng Yan, Xianggang Yu, Yipeng Qin, Yushuang Wu, Xiaoguang Han, and Shuguang Cui.
\newblock Pixel-level intra-domain adaptation for semantic segmentation.
\newblock In \emph{The 29th ACM International Conference on Multimedia}, pages 404--413, 2021.

\bibitem[Yu et~al.(2024{\natexlab{a}})Yu, Yao, Zhang, He, Han, Cui, Hu, Liu, Zheng, Sun, et~al.]{yu2024rlhf}
Tianyu Yu, Yuan Yao, Haoye Zhang, Taiwen He, Yifeng Han, Ganqu Cui, Jinyi Hu, Zhiyuan Liu, Hai-Tao Zheng, Maosong Sun, et~al.
\newblock Rlhf-v: Towards trustworthy mllms via behavior alignment from fine-grained correctional human feedback.
\newblock In \emph{Proceedings of the IEEE/CVF Conference on Computer Vision and Pattern Recognition}, pages 13807--13816, 2024{\natexlab{a}}.

\bibitem[Yu et~al.(2024{\natexlab{b}})Yu, Zhang, Yao, Dang, Chen, Lu, Cui, He, Liu, Chua, et~al.]{yu2024rlaif}
Tianyu Yu, Haoye Zhang, Yuan Yao, Yunkai Dang, Da Chen, Xiaoman Lu, Ganqu Cui, Taiwen He, Zhiyuan Liu, Tat-Seng Chua, et~al.
\newblock Rlaif-v: Aligning mllms through open-source ai feedback for super gpt-4v trustworthiness.
\newblock \emph{arXiv}, 2024{\natexlab{b}}.

\bibitem[Zhang et~al.(2021)Zhang, Zhang, Zhang, Chen, Wang, and Wen]{zhang2021prototypical}
Pan Zhang, Bo Zhang, Ting Zhang, Dong Chen, Yong Wang, and Fang Wen.
\newblock Prototypical pseudo label denoising and target structure learning for domain adaptive semantic segmentation.
\newblock In \emph{The IEEE/CVF Conference on Computer Vision and Pattern Recognition (CVPR)}, 2021.

\bibitem[Zhao et~al.(2025)Zhao, Zhu, Guo, Wang, Wang, Meng, and Zhang]{zhao2025mllm}
Hongbo Zhao, Fei Zhu, Haiyang Guo, Meng Wang, Rundong Wang, Gaofeng Meng, and Zhaoxiang Zhang.
\newblock Mllm-cl: Continual learning for multimodal large language models.
\newblock \emph{arXiv}, 2025.

\bibitem[Zhu et~al.(2017)Zhu, Park, Isola, and Efros]{zhu2017unpaired}
Jun-Yan Zhu, Taesung Park, Phillip Isola, and Alexei~A Efros.
\newblock Unpaired image-to-image translation using cycle-consistent adversarial networks.
\newblock In \emph{The IEEE/CVF International Conference on Computer Vision (ICCV)}, 2017.

\bibitem[Zou et~al.(2018)Zou, Yu, Kumar, and Wang]{zou2018unsupervised}
Yang Zou, Zhiding Yu, BVK~Vijaya Kumar, and Jinsong Wang.
\newblock Unsupervised domain adaptation for semantic segmentation via class-balanced self-training.
\newblock In \emph{European Conference on Computer Vision (ECCV)}, 2018.

\end{thebibliography}
}
\clearpage
\appendix
\maketitlesupplementary

\section{Proofs of the Theoretical Results}
\label{sec:proofs}

\subsection{Proof of Theorem~\ref{thm:gradient}}
\label{sec:proof_gradient}

\begin{assumption}\label{assump:fixed}
\textbf{Fixed Behavior Representations and Regularity.}
The maps $B_D,B_C$, kernels, source distributions, and target input law are fixed with respect to $\theta$. The policy is differentiable with parameter-independent response support. Differentiation can be interchanged with expectation, and the score-weighted features are integrable. In particular, bounded kernels and $\E\|\nabla_{\theta}\log\pi_{\theta}(y\mid x)\|<\infty$, with a local dominating integrable bound, suffice for the calculations below.
\end{assumption}

\noindent\textbf{Proof.}
Let $\theta_i$ be coordinate $i$ of the policy parameters and $g_i(x,y)=\partial_{\theta_i}\log\pi_{\theta}(y\mid x)$ its scalar sequence-score component. For $a\in\{D,C\}$, the fixed feature map and score-function identity give
\begin{equation}
\partial_{\theta_i}\mathbf{\boldsymbol{\mu}}_{a,t}^{\theta}
=\E\big[\mathbf{\boldsymbol{\phi}}_a(B_a(x_t,y_t))g_i(x_t,y_t)\big].
\label{eq:mean_embedding_gradient}
\end{equation}
Write $\mathcal J_D=-\mathcal D_D/2$ and $\mathcal J_C=-\mathcal D_C/2$. Differentiating the squared Hilbert-space norm yields
\begin{equation}
\begin{split}
\partial_{\theta_i}\mathcal J_D
&=\langle\mathbf{\boldsymbol{\mu}}_{D,s}^+-\mathbf{\boldsymbol{\mu}}_{D,t}^{\theta},\partial_{\theta_i}\mathbf{\boldsymbol{\mu}}_{D,t}^{\theta}\rangle_{\mathcal H_D}\\
&=\E\big[\langle\mathbf{\boldsymbol{\mu}}_{D,s}^+-\mathbf{\boldsymbol{\mu}}_{D,t}^{\theta},\mathbf{\boldsymbol{\phi}}_D(\mathbf{z}_{D,t})\rangle_{\mathcal H_D}g_i\big]\\
&=\E[r_D^{\theta}(\mathbf{z}_{D,t})g_i].
\end{split}
\label{eq:domain_gradient_proof}
\end{equation}
For compatibility, Eqn.~\eqref{eq:compatibility_expand} gives
\begin{equation}
\begin{split}
\mathcal J_C(\theta)&=\langle\mathbf{\boldsymbol{\mu}}_{C,s}^+-\mathbf{\boldsymbol{\mu}}_{C,s}^-,\mathbf{\boldsymbol{\mu}}_{C,t}^{\theta}\rangle_{\mathcal H_C}+c_C,\\
c_C&=\tfrac12\big(\|\mathbf{\boldsymbol{\mu}}_{C,s}^-\|_{\mathcal H_C}^2-\|\mathbf{\boldsymbol{\mu}}_{C,s}^+\|_{\mathcal H_C}^2\big).
\end{split}
\label{eq:compatibility_affine}
\end{equation}
Here $c_C$ depends only on the two source distributions and is constant with respect to $\theta$. Since $c_C$ and the source means are fixed,
\begin{equation}
\begin{split}
\partial_{\theta_i}\mathcal J_C
&=\langle\mathbf{\boldsymbol{\mu}}_{C,s}^+-\mathbf{\boldsymbol{\mu}}_{C,s}^-,\partial_{\theta_i}\mathbf{\boldsymbol{\mu}}_{C,t}^{\theta}\rangle_{\mathcal H_C}\\
&=\E[r_C(\mathbf{z}_{C,t})g_i].
\end{split}
\end{equation}
Multiplying by the fixed weights and summing proves Eqn.~\eqref{eq:theorem_reward_equivalence} for each coordinate, hence for the full gradient.\hfill$\square$

\subsection{Proof of Proposition~\ref{prop:margin}}
\label{sec:proof_margin}

\noindent\textbf{Proof.}
MMD vanishes between identical distributions and is symmetric. Substitution in Eqn.~\eqref{eq:compatibility_functional} gives
\begin{equation}
\mathcal J_C(P_{C,s}^+)=\tfrac12\Delta_{+-}^2,\qquad
\mathcal J_C(P_{C,s}^-)=-\tfrac12\Delta_{+-}^2.
\end{equation}
Taking their difference proves the result. Equivalently, the expected witness difference is
\begin{equation}
\E_{P_{C,s}^+}r_C-\E_{P_{C,s}^-}r_C
=\|\mathbf{\boldsymbol{\mu}}_{C,s}^+-\mathbf{\boldsymbol{\mu}}_{C,s}^-\|_{\mathcal H_C}^2.
\end{equation}
\hfill$\square$

\subsection{Proof of Theorem~\ref{thm:risk}}
\label{sec:proof_risk}

\begin{assumption}\label{assump:sufficiency}
\textbf{Multimodal Behavior Sufficiency.}
There is a domain-invariant loss function $\ell^\star(\mathbf{z})$ on $\mathbf{z}=B_D(x,y)$ whose value equals the conditional expected task loss for the source-positive and target behavior laws. Furthermore, $\ell^\star\in\mathcal H_D$ and $\|\ell^\star\|_{\mathcal H_D}\leq\Lambda$. Thus both domains share the same expected response-quality function in this representation.
\end{assumption}

\noindent\textbf{Proof.}
By the reproducing property and linearity of expectation,
\begin{equation}
R_t(\theta)-R_s^+
=\langle\ell^\star,\mathbf{\boldsymbol{\mu}}_{D,t}^{\theta}-\mathbf{\boldsymbol{\mu}}_{D,s}^+\rangle_{\mathcal H_D}.
\end{equation}
Cauchy--Schwarz then gives
\begin{equation}
\begin{split}
|R_t(\theta)-R_s^+|
&\leq\|\ell^\star\|_{\mathcal H_D}\|\mathbf{\boldsymbol{\mu}}_{D,t}^{\theta}-\mathbf{\boldsymbol{\mu}}_{D,s}^+\|_{\mathcal H_D}\\
&\leq\Lambda\MMD_D(P_{D,t}^{\theta},P_{D,s}^+).
\end{split}
\end{equation}
The one-sided bound follows immediately.\hfill$\square$

\subsection{Proof of Proposition~\ref{prop:group}}
\label{sec:proof_group}

We use Assumption~\ref{assump:fixed}, together with the independent sampling and fixed-reward conditions stated in Proposition~\ref{prop:group}.

\noindent\textbf{Proof.}
The score has zero conditional mean because
\begin{equation}
\E[\mathbf{g}_k\mid x_t]=\sum_y\pi_{\theta}(y\mid x_t)\nabla_{\theta}\log\pi_{\theta}(y\mid x_t)
=\nabla_{\theta} 1=\mathbf{0}.
\end{equation}
For $j\neq k$, conditional independence gives $\E[r_j\mathbf{g}_k]=\E[r_j]\E[\mathbf{g}_k]=\mathbf{0}$. All self-terms have expectation $\E[r\mathbf{g}]$. Expanding the group mean therefore yields
\begin{equation}
\begin{split}
\E\left[\frac1K\sum_k A_k\mathbf{g}_k\right]
&=\frac1K\sum_k\E[r_k\mathbf{g}_k]-\frac1{K^2}\sum_{k,j}\E[r_j\mathbf{g}_k]\\
&=\E[r\mathbf{g}]-\frac{K}{K^2}\E[r\mathbf{g}]
=\frac{K-1}{K}\E[r\mathbf{g}].
\end{split}
\end{equation}
This proves the claim. Averaging over $x_t$ and independent banks preserves the identity.\hfill$\square$

\section{Notation and Training Procedure}
\label{sec:appendix}

Table~\ref{tab:notation} summarizes the notation. The domain and compatibility spaces remain distinct throughout the objective, witness construction, and proofs. Appendix~\ref{sec:proofs} contains the complete proofs of the two theorems and two propositions; the following sections clarify estimator and implementation details.

\noindent\textbf{Training Procedure.}
Algorithm~\ref{alg:training} provides the complete procedure.

\begin{table}[t]
\centering
\caption{\textbf{Notation of the Proposed Framework.} The index $a\in\{D,C\}$ specifies the behavior space; means from different spaces are never subtracted.}
\label{tab:notation}
\small
\setlength{\tabcolsep}{4pt}
\begin{tabular}{@{}l|p{0.7\linewidth}@{}}
\hline
Symbol & Meaning \\
\hline
$\mathbf{h},H$ & Hidden-state vector and hidden-state function \\
$\mathbf{z},\mathbf{u}$ & Behavior vectors in a kernel input space \\
$\theta,\theta_i$ & Policy parameter vector and its scalar coordinate \\
$x=(v,q)$ & Image/video and textual question or instruction \\
$y,L_y$ & Response sequence and its length \\
$\pi_{\theta},\pi_{\theta_{\mathrm{ref}}}$ & Trainable policy and rollout snapshot \\
$B_D,B_C$ & Domain and compatibility representations \\
$P_{a,s}^+,P_{a,t}^{\theta}$ & Correct source and generated target behavior laws \\
$P_{C,s}^-$ & Constructed incompatible source behavior law \\
$k_a,\mathbf{\boldsymbol{\phi}}_a,\mathcal H_a$ & Kernel, feature map, and RKHS for space $a$ \\
$\mathbf{\boldsymbol{\mu}}_{a,s}^+,\mathbf{\boldsymbol{\mu}}_{a,t}^{\theta}$ & Corresponding kernel mean embeddings \\
$\mathbf{\boldsymbol{\mu}}_{C,s}^-$ & Incompatible source mean embedding \\
$C_D^{\theta},C_C$ & Analytical MMD witnesses \\
$r_D^{\theta},r_C$ & Domain and compatibility rewards \\
$\lambda_D,\lambda_C$ & Relative weights of the two rewards \\
$\eta,\beta,\varepsilon$ & Adaptation scale, KL weight, clipping threshold \\
$K,M_+,M_-,N$ & Group size and positive/negative/target bank sizes \\
$\sigma_a,\epsilon_B,\epsilon_A$ & Kernel bandwidth and numerical stabilizers \\
\hline
\end{tabular}
\end{table}

\begin{algorithm}[!t]
\caption{Domain-Adaptive Policy Optimization}
\label{alg:training}
\small
\begin{algorithmic}[1]
\Require Source pairs $\mathcal D_s$, target inputs $\mathcal D_t$, pretrained LMM
\State Reserve source calibration data; exclude it from source SFT and banks.
\State Fit source-SFT policy; initialize $\pi_\theta$ and freeze a copy as $\pi_{\mathrm{sft}}$.
\State Construct $\mathcal S_D^+,\mathcal S_C^+,\mathcal S_C^-$ using $\pi_{\mathrm{sft}}$; calibrate and freeze kernels on source data.
\For{each adaptation round}
    \State Set $\theta_{\mathrm{ref}}\gets\theta$.
    \State Independently sample $N$ target inputs and one response each from $\pi_{\theta_{\mathrm{ref}}}$; encode bank $\mathcal T_D$ using $\pi_{\mathrm{sft}}$.
    \State Sample update inputs $x_t$ independently of the auxiliary bank.
    \State Draw $K$ independent responses per update input using $\pi_{\theta_{\mathrm{ref}}}$.
    \State Compute $B_D,B_C$ using $\pi_{\mathrm{sft}}$ and rewards using Eqn.~\eqref{eq:empirical_rewards}.
    \State Combine rewards, compute group advantages, and detach their values.
    \State Sample labeled source pairs for source SFT.
    \State Update policy adapters $\theta$ using GRPO and source SFT.
\EndFor
\end{algorithmic}
\end{algorithm}

\section{Benchmark Protocol and Evaluation Details}
\label{sec:deferred}

Our benchmarks contains eight scenarios: VQAv2$\rightarrow$VizWiz, OCR-VQA$\rightarrow$TextVQA, TextVQA$\rightarrow$DocVQA, and five heterogeneous MLLM-CL transfers. All main comparisons use Qwen2.5-VL-3B, Qwen3-VL-4B, and Qwen3-VL-8B.

Tables~\ref{tab:benchmarks} and~\ref{tab:lodo_protocol} give question--answer counts, not unique-image counts. For each held-out MLLM-CL domain indexed by $b$, let $\mathcal D_j^{\mathrm{train}}$ be the labeled training split of domain $j$. We use
\begin{equation}
\mathcal D_s=\bigcup_{j\ne b}\mathcal D_j^{\mathrm{train}},\qquad
\mathcal D_t=\{x:(x,y)\in\mathcal D_b^{\mathrm{train}}\}.
\label{eq:lodo_protocol}
\end{equation}
Here the union supplies the four labeled source domains, while the set of inputs from domain $b$ forms the unlabeled target dataset. The held-out domain's training answers and answer-related metadata are removed from adaptation manifests. Source evaluation combines the other four domains' evaluation splits. The test set of domain $b$ is used only for reporting after model choices are fixed.

\begin{table}[t]
\centering
\caption{\textbf{VQA and OCR Benchmark Protocols.} Question--answer counts for VQAv2$\rightarrow$VizWiz, OCR-VQA$\rightarrow$TextVQA, and M$^3$IT TextVQA$\rightarrow$DocVQA. 
}
\label{tab:benchmarks}
\small
\setlength{\tabcolsep}{2pt}
\begin{tabular}{@{}l|rrr@{}}
\hline
Split & VizWiz & TextVQA & DocVQA \\
\hline
Source train & 443,757 & 798,312 & 27,113 \\
Source evaluation & 214,354 & 99,926 & 4,192 \\
Target train & 20,523 & 34,585 & 39,463 \\
Target development & 4,319 & 1,002 & 5,349 \\
Target reporting & 8,000 & 3,998 & 5,349 \\
Reporting split & Test & Val. subset & Dev. only \\
\hline
\end{tabular}
\end{table}

\begin{table}[t]
\centering
\caption{\textbf{Heterogeneous Multi-Source Protocols.} Cleaned question--answer counts. Each target uses the other four domains as labeled sources; source counts combine those domains. 
}
\label{tab:lodo_protocol}
\footnotesize
\setlength{\tabcolsep}{12pt}
\begin{tabular}{@{}l|rrrr@{}}
\hline
Target & \makecell{Source\\train} & \makecell{Source\\eval.} & \makecell{Target\\train} & \makecell{Target\\test} \\
\hline
\makecell[l]{Autonomous\\Driving} & 173,589 & 37,477 & 59,960 & 10,000 \\
Finance & 173,549 & 37,477 & 60,000 & 10,000 \\
Medical & 210,707 & 37,687 & 22,842 & 9,790 \\
\makecell[l]{Remote\\Sensing} & 173,549 & 37,477 & 60,000 & 10,000 \\
Science & 202,802 & 39,790 & 30,747 & 7,687 \\
\hline
\end{tabular}
\end{table}

\end{document}